\documentclass[10pt,twocolumn,letterpaper]{article}

\usepackage[pagenumbers]{cvpr}

\renewcommand{\paragraph}[1]{\vspace{.5em}\noindent\textbf{#1}\hspace{.5em}}

\usepackage[T1]{fontenc}
\usepackage{multirow,makecell,colortbl}
\usepackage{pifont}
\usepackage{adjustbox}
\usepackage{tikz}
\usetikzlibrary{positioning,arrows.meta,fit,backgrounds,calc}

\definecolor{markgreen}{RGB}{0,190,0}
\definecolor{markred}{RGB}{230,0,0}
\newcommand{\cmark}{\textcolor{markgreen}{\ding{51}}}

\definecolor{markamber}{RGB}{230,150,0}

\definecolor{cvprblue}{rgb}{0.21,0.49,0.74}
\usepackage[pagebackref,breaklinks,colorlinks,allcolors=cvprblue]{hyperref}

\title{EgoREACH: A Real-World Egocentric Dataset of Actions, Camera Trajectories, and 3D Hand Poses at Work}

\author{
  Jikai Wang\textsuperscript{1,6 *} \quad
  Tianrui Wang\textsuperscript{2 *} \quad
  Justin Yue\textsuperscript{3} \quad
  Bowen Wen\textsuperscript{4} \\
  Ziqian Wang\textsuperscript{5} \quad
  Kuan Fang\textsuperscript{2} \quad
  Hang Qiu\textsuperscript{3} \quad
  Xiaochen Liu\textsuperscript{6} \quad
  Yu Xiang\textsuperscript{1} \\[0.5em]
  \small \textsuperscript{1}The University of Texas at Dallas \quad
    \textsuperscript{2}Cornell University \quad
    \textsuperscript{3}University of California, Riverside \\
  \small \textsuperscript{4}NVIDIA \quad
    \textsuperscript{5}Monta Vista High School \quad
    \textsuperscript{6}DeepReach AI \\[0.2em]
  \small \textsuperscript{*}Equal contribution
}

\usepackage{etoolbox}
\makeatletter
\apptocmd{\@maketitle}{%
  \par\noindent
  \begin{minipage}{\textwidth}
    \centering
    \includegraphics[width=\linewidth]{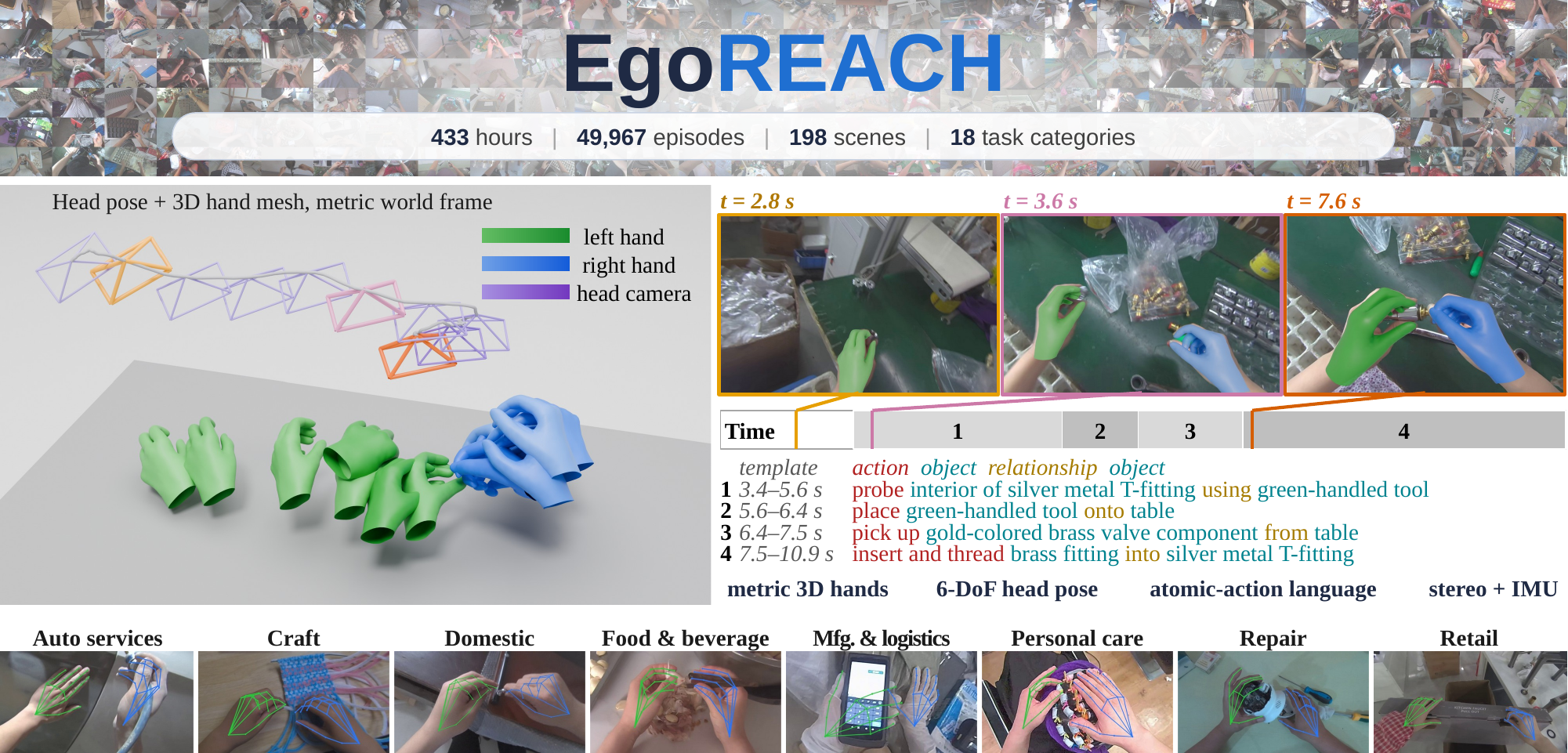}\par
    \captionsetup{hypcap=false}
    \captionof{figure}{\textbf{Everyday work in EgoREACH.} Workplace examples, metric camera and hand motion, and atomic-action annotations.}
    \label{fig_intro}
  \end{minipage}\par
  \vspace{0.8em}%
}{}{\PackageError{teaser}{Could not patch \string\@maketitle}{}}
\makeatother

\begin{document}
\maketitle

\begin{abstract}

Capturing diverse human manipulation skills in real-world environments is essential for advancing visual understanding and robot learning, yet obtaining accurate 3D motion annotations at scale remains challenging.
We introduce EgoREACH\footnote{REACH refers to \textbf{R}eal-world \textbf{E}gocentric \textbf{A}ctions, \textbf{C}amera trajectories and \textbf{H}and poses.}, a large-scale egocentric dataset capturing workers performing their everyday jobs, combining diverse real-world manipulation activities with spatially consistent camera trajectories, 3D hand poses, and time-aligned atomic-action descriptions.
To generate these annotations at scale, we develop StereoREACH, an automatic pipeline that integrates stereo geometry, camera tracking, and inertial measurements to reconstruct camera and hand motion in a shared, gravity-aligned metric coordinate frame.
We validate annotation accuracy against an independent multi-camera reference and demonstrate the use of EgoREACH for downstream learning.
Downstream experiments show that EgoREACH improves egocentric hand pose estimation and makes pretrained robot policies more robust to unseen distractors in simulation.
EgoREACH contains 433 hours of calibrated stereo video spanning 49,967 episodes, 37 workplace types, and 8 domains. To support research on human activity understanding, robot learning, and world modeling, we release EgoREACH and StereoREACH at \url{https://irvlutd.github.io/EgoREACH/}.

\end{abstract}
\vspace{-1.2em}

\section{Introduction}
\label{sec:intro}

Human hands perform a remarkable diversity of manipulation skills in everyday work, from assembling mechanical components to cutting hair and repairing equipment.
These activities involve specialized tools, complex hand-object interactions, and task-specific motion patterns that are difficult to capture comprehensively in controlled laboratory environments.
Recording workers as they perform their jobs offers an opportunity to study human manipulation in natural settings and provide diverse demonstrations for robot learning.
Recent advances in learning from human videos have demonstrated the potential of such data for robotic manipulation~\cite{vitra,egomimic,egoscale}.
However, realizing this potential requires not only diverse recordings but also accurate motion annotations that capture how hands move and interact with the physical world.

Existing datasets provide workplace videos~\cite{egoviz120,egolive}, camera and hand annotations~\cite{egodex,egoverse,openaoe}, and stereo-derived geometry~\cite{egoxperience}.
Nevertheless, obtaining diverse workplace recordings with synchronized, geometrically validated metric hand motion and action descriptions remains challenging (\cref{tab:datasets}).
In head-mounted video, apparent hand motion combines hand movement and camera egomotion, making it difficult to recover hand trajectories in a consistent physical coordinate system.
Variations in hand shape, frequent occlusions, and the presence of other people's hands further complicate automatic annotation.
Accurate camera and hand trajectories in a shared metric frame are essential for analyzing hand workspaces and manipulation patterns at physical scale, while temporally aligned action descriptions connect these measurements to meaningful task steps.

We introduce \textbf{EgoREACH}, a large-scale egocentric dataset capturing human manipulation in real-world workplaces.
EgoREACH contains \textbf{433 hours of calibrated stereo RGB video} organized into \textbf{49,967 episodes spanning 37 workplace types across 8 domains} (\cref{fig_intro}).
The dataset provides synchronized IMU measurements, stereo depth, camera trajectories, and 3D hand poses in a shared metric frame within each recording, together with time-aligned atomic-action descriptions.
By combining diverse workplace activities with metric motion and semantic annotations, EgoREACH enables systematic analysis of manipulation skills across jobs and provides rich demonstrations for learning robotic manipulation.

To construct EgoREACH, we develop \textbf{StereoREACH}, an automatic annotation pipeline that integrates metric camera tracking, stereo geometry, and temporally consistent hand reconstruction (\cref{sec:pipeline}).
Stereo depth anchors camera tracking to metric scale, while association across views and time identifies the camera wearer's hands and distinguishes them from those of other people.
Reliable two-view observations are used to estimate a recording-specific hand shape, which is subsequently held fixed during temporal pose fitting.
By recovering camera and hand trajectories in a shared metric frame, StereoREACH enables physically meaningful motion annotations without requiring an external motion-capture system during workplace recording.

We evaluate the geometric accuracy of StereoREACH and the downstream use of EgoREACH.
Against an independent multi-camera reference, StereoREACH achieves 15.7\,mm mean hand MPJPE, reducing error by 27\% compared with a recent monocular baseline~\cite{egohand}.
Training with EgoREACH improves egocentric hand pose estimation by 4.2\% and increases robot manipulation success under unseen distractors from 30.5\% to 38.3\% compared with EgoDex~\cite{egodex} (\cref{sec:validation,sec:bench_handpose,sec:bench_vla}).
We will release EgoREACH and StereoREACH to support research on egocentric hand motion understanding, robotic skill learning, and world modeling.

Our contributions are:
\begin{itemize}
    \item \textbf{EgoREACH: real-world manipulation dataset.}
    A large-scale egocentric stereo dataset covering 37 workplace types, with synchronized metric hand and camera trajectories, depth, IMU measurements, and atomic-action descriptions.

    \item \textbf{StereoREACH: metric hand motion reconstruction.}
    An automatic stereo annotation pipeline combining metric camera tracking, wearer-hand association, recording-specific hand shape estimation, and temporally consistent pose optimization.

    \item \textbf{Geometric validation and hand pose learning.}
    Independent validation of annotation accuracy and cross-dataset, equal-budget experiments demonstrating the benefits of EgoREACH for hand pose estimation.

    \item \textbf{Robot policy pretraining.}
    Matched-data pretraining experiments demonstrating improved robustness to unseen distractors in robotic manipulation.
\end{itemize}

\section{Related Work}
\label{sec:related}

\begin{table*}[t]
\centering
\footnotesize
\setlength{\tabcolsep}{2pt}
\caption{\textbf{Comparison of egocentric datasets.}
Video hours are counted per wearer without duplicating synchronized views; activities are representative.
Hand representations include model-derived joints, while ``3D keypoints'' denotes no specified parametric model.
Camera pose denotes 6-DoF tracking via SLAM (including Aria MPS~\cite{aria}), motion capture (Mocap), or native device tracking (Device).
Depth denotes dense maps; ``Not disclosed'' indicates an unspecified annotation source.
Ego-Exo4D~\cite{egoexo4d} provides hand annotations for a subset, and HOT3D~\cite{hot3d} entries correspond to Aria and Quest~3, respectively.}
\vspace{-2mm}
\label{tab:datasets}
\begin{adjustbox}{max width=\linewidth}
\begin{tabular}{@{}lrlllllcc@{}}
\toprule
Dataset & Hours & Activity coverage & Video type & \makecell[l]{Hand\\representation} & \makecell[l]{Hand-label\\source} & \makecell[l]{Camera-pose\\source} & Depth & Language \\
\midrule
\multicolumn{9}{@{}l}{\textit{Mono}} \\
Ego-Exo4D~\cite{egoexo4d} & 221 & Cooking, bike repair, sports, etc. & RGB mono & 3D keypoints & Corrected multi-view & SLAM & -- & \cmark \\
EgoDex~\cite{egodex} & 829 & Tabletop manipulation & RGB mono & 3D keypoints & Device tracking & Device & -- & \cmark \\
EgoVerse-A~\cite{egoverse} & 75 & Six tabletop tasks & RGB mono & 3D keypoints & Aria MPS & SLAM & -- & \cmark \\
Open-AoE~\cite{openaoe} & 2,000 & Daily/work tasks & RGB mono & MANO & HaWoR~\cite{hawor} & SLAM & -- & \cmark \\
\midrule
\multicolumn{9}{@{}l}{\textit{Stereo}} \\
HOT3D~\cite{hot3d} & 6.5 / 7.4 & Object interaction & \makecell[l]{RGB mono /\\Grayscale stereo} & MANO / UmeTrack~\cite{umetrack} & Mocap & SLAM / Mocap & -- & -- \\
EgoViz-120~\cite{egoviz120} & 120.4 & Cleaning, food prep., laundry, etc. & RGB stereo & 3D keypoints & Not disclosed & Not disclosed & \cmark & \cmark \\
EgoVerse (RGB stereo)~\cite{egoverse} & 933.5 & Daily/work tasks & RGB stereo & 3D keypoints & Not disclosed & Not disclosed & \cmark & \cmark \\
\midrule
\rowcolor{gray!10}
\textbf{EgoREACH (ours)} & \textbf{433} & \textbf{Manufacturing, craft, repair, etc.} & \textbf{RGB stereo} & \textbf{MANO} & \textbf{\makecell[l]{StereoREACH (\cref{sec:pipeline})}} & \textbf{SLAM} & \textbf{\cmark} & \textbf{\cmark} \\
\bottomrule
\end{tabular}
\end{adjustbox}
\end{table*}

\Cref{tab:datasets} compares egocentric datasets that are publicly available for research. Further datasets and annotation methods are compared in \cref{sec:supp_dataset_comparison}.

\paragraph{Egocentric manipulation datasets.}
Existing egocentric datasets support a range of research objectives, from activity understanding to geometric reconstruction and manipulation learning.
EPIC-KITCHENS-100~\cite{epickitchens100} and Ego4D~\cite{ego4d} provide broad coverage of everyday activities, while Ego-Exo4D~\cite{egoexo4d} incorporates expert demonstrations and multi-view hand annotations.
HOI4D~\cite{hoi4d} and HOT3D~\cite{hot3d} focus on detailed hand--object geometry.
For learning from human demonstrations, EgoMimic~\cite{egomimic} and EgoDex~\cite{egodex} combine egocentric video with device-derived hand motion, while Open-AoE~\cite{openaoe} emphasizes accessible smartphone-based capture, structured annotations, and downstream learning tools.
EgoVerse~\cite{egoverse} integrates academic and industrial demonstrations; \cref{tab:datasets} distinguishes its academic Aria subset (EgoVerse-A) from the subsequent RGB-stereo release.

Several datasets also capture manipulation in real workplaces.
Egocentric-10K~\cite{egocentric10k} includes factory footage, EgoViz-120~\cite{egoviz120} records workers performing their jobs, and EgoLive~\cite{egolive} focuses on service-oriented activities.
Xperience-10M~\cite{xperience10m} further spans workplace and everyday activities, while concurrent EgoXperience~\cite{egoxperience} provides aligned camera, scene, hand, and object annotations for scripted manipulation and locomotion.
Building on these efforts, \textbf{EgoREACH} expands the coverage of natural workplace manipulation across manufacturing, craft, repair, and other domains, with synchronized camera and hand trajectories in a shared metric coordinate frame.
Beyond dataset scale and pose diversity, we analyze job-specific motion patterns with collection sites held out, providing a complementary perspective on the diversity of real-world manipulation (\cref{sec:dataset,sec:supp_occupation_motion}).

\paragraph{Stereo annotation pipelines.}
Existing stereo annotation pipelines differ in how they recover metric scale, associate hands with the camera wearer, and enforce shape and temporal consistency.
EgoLive~\cite{egolive} refines HaMeR~\cite{hamer} hand estimates using stereo observations and tracks camera motion with stereo--inertial ORB-SLAM3~\cite{orbslam3}.
EgoX-Engine~\cite{egoxperience} triangulates RGB-stereo hand keypoints, fits MANO using depth and temporal constraints, and employs four headset cameras for SLAM.
MEgoVista~\cite{megovista} predicts hand ownership during detection, fuses depth from three fisheye cameras, and optimizes hand motion over time.

StereoREACH builds on WiLoR~\cite{wilor} for hand estimation and DROID-W~\cite{droidw} for camera tracking, combining stereo geometry and temporal optimization for metric hand reconstruction.
It identifies the wearer's hands through geometric and temporal association rather than predicting ownership during detection, while stereo depth constrains every camera bundle adjustment to maintain metric scale.
Like EgoX-Engine~\cite{egoxperience} and HOT3D~\cite{hot3d}, StereoREACH enforces hand shape consistency, but estimates a recording-specific shape from reliable stereo observations and fixes it during pose fitting, without separate calibration.

\begin{figure*}
\centering
\includegraphics[width=\textwidth]{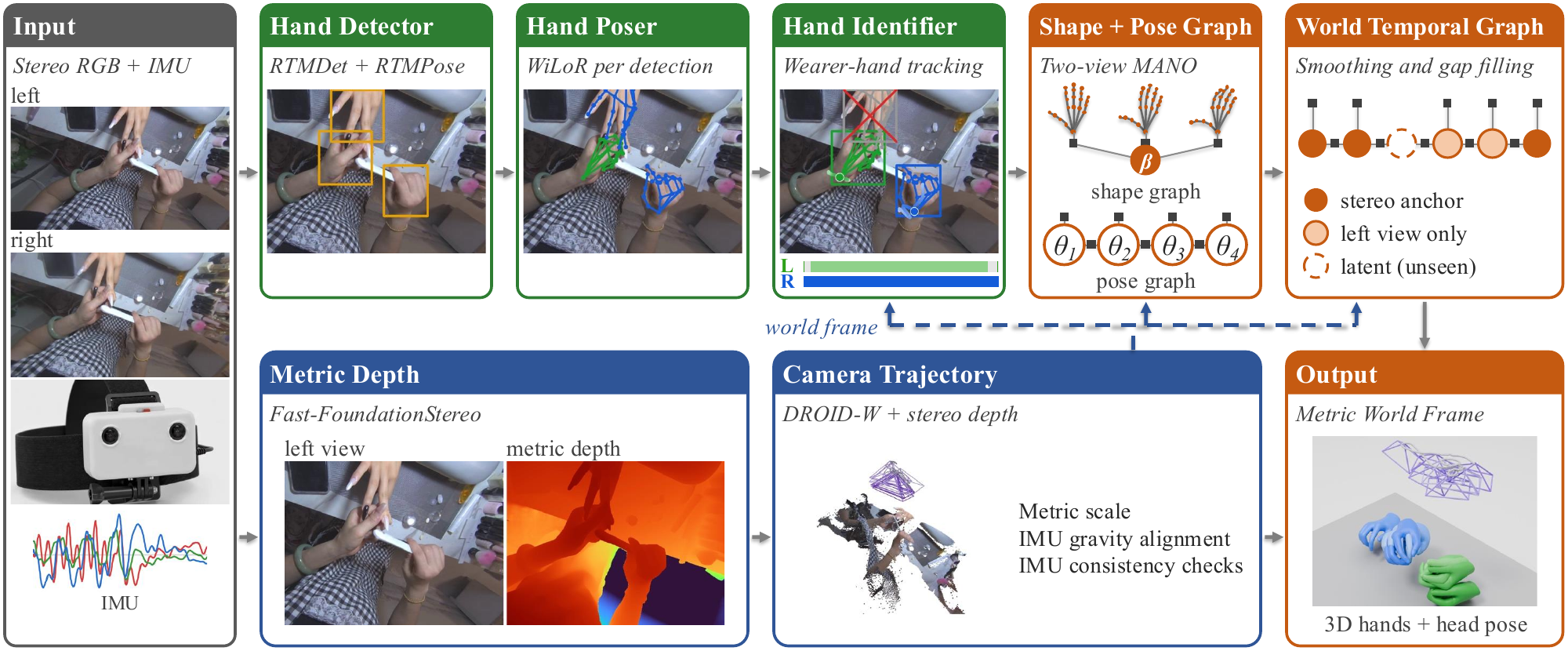}
\caption{\textbf{StereoREACH: automatic annotation of metric camera and hand motion.} In the graph diagrams, circles denote variables and squares denote factors.}
\vspace{-4mm}
\label{fig:pipeline}
\end{figure*}

\paragraph{Robot learning and world modeling.}
Human demonstrations provide a valuable source of visual and motion data for learning robotic manipulation.
EgoMimic~\cite{egomimic} explores human--robot co-training, while VITRA~\cite{vitra} and EgoScale~\cite{egoscale} leverage human demonstrations for policy pretraining and adaptation.
EgoVerse~\cite{egoverse} investigates human--robot alignment, and concurrent EgoWild2Dex~\cite{egowild2dex} studies transferring everyday human activities to dexterous robotic manipulation.
Concurrent Ego4WAM~\cite{ego4wam} further examines the relative benefits of longer demonstrations and broader task diversity.
Beyond policy learning, human videos also support learning predictive models of physical interactions.
DreamDojo~\cite{dreamdojo} learns latent actions from human video, PEVA~\cite{peva} conditions future-frame prediction on body motion, and HandsOnWorld~\cite{handsonworld} leverages camera and hand trajectories reconstructed by HaWoR~\cite{hawor} in a shared world coordinate frame.
Together, these works highlight the importance of combining diverse visual experience with structured motion and action information.
EgoREACH contributes real-world workplace recordings with stereo depth, metric camera and hand trajectories, and atomic-action descriptions, providing complementary data for robot policy learning and action-conditioned world modeling.

\section{Data Collection}
\label{sec:capture}

\paragraph{Recording device.}
We use a head-mounted rig with hardware-synchronized stereo RGB cameras and an IMU, as shown in Fig.~\ref{fig:pipeline}.
The stereo cameras capture hand-object interactions and enable metric depth estimation, while the IMU supports gravity alignment.
Each recording includes camera and IMU calibration for accurate geometric reconstruction (\cref{sec:supp_capture}).

\paragraph{Workplaces and work.}
The recordings come from real workplaces and real homes in 8 domains, from factory assembly and automotive repair to haircut and housework.
The workers do their own work. Activities are not staged or scripted for recording.
All workers provided informed consent, and faces and license plates are blurred before release. More details are in \cref{sec:supp_capture}.

\section{StereoREACH Annotation Pipeline}
\label{sec:pipeline}

StereoREACH annotates each full recording from its calibrated stereo video and IMU measurements (\cref{fig:pipeline}), without manual 3D annotation.
The camera branch places the camera in a metric world frame, the hand branch finds the wearer's two hands, and three graph optimizations turn the per-view hand estimates into metric 3D hands in the same world frame.
\Cref{sec:validation} measures the error of the result against an independent reference.

\subsection{Metric Depth and Camera Trajectory}
\label{sec:pipe_camera}

We estimate disparity for each rectified stereo pair using Fast-FoundationStereo~\cite{fastfoundationstereo} and convert it to metric depth using the calibrated stereo baseline.
For camera tracking, we adopt DROID-W~\cite{droidw}, an uncertainty-aware extension of DROID-SLAM~\cite{droidslam} designed for dynamic scenes, with two modifications.
First, we replace the original monocular depth prior with stereo-derived metric depth and incorporate it as an inverse-depth prior for each keyframe in every bundle adjustment, rather than only in local optimization.
This provides metric-scale camera trajectories (\cref{tab:lab_head}).
Second, we introduce a bounded keyframe buffer to limit memory consumption during hours-long recordings.
Finally, we use accelerometer measurements to align recordings and episodes with gravity and reject intervals where estimated camera rotations are inconsistent with gyroscope measurements (\cref{sec:supp_pipeline,sec:supp_capture}).

\subsection{Hand Pose Estimation and Wearer Association}
\label{sec:pipe_hands}
\paragraph{Detection and per-view pose.}
In both rectified views, RTMDet-m~\cite{rtmdet} detects hand boxes and handedness, and RTMPose-m~\cite{rtmpose} predicts 2D keypoints that extend each box to the whole hand.
To detect egocentric hands, including gloved hands, we trained both models on public hand datasets~\cite{hoi4d,wilor,hocap,dexycb,ho3d}, none of which is used as a test set in \cref{sec:benchmark}.
For each detection, WiLoR~\cite{wilor} estimates MANO~\cite{mano} hand pose and shape parameters, along with 2D hand keypoints.
We retain all detected hand candidates for subsequent wearer-hand association.

\paragraph{Wearer-hand association.}
Workplace recordings often contain other people's hands, such as clients' or colleagues'.
We identify the camera wearer's hands using stereo geometry, anatomical reach constraints, and temporal consistency rather than appearance.
Same-handedness detections across stereo views are matched by epipolar consistency and triangulated into metric palm positions.
We track each of the wearer's hands in the world frame defined by the camera trajectory, separating hand motion from camera egomotion.
Tracks reject implausible wrist motion and favor candidates within the wearer's reach.
Forward and backward tracking results are reconciled, while unmatched detections remain unassigned.
Gaps in reliable stereo observations divide tracks into clips.
Implementation details and thresholds are provided in \cref{sec:supp_pipeline}.

\subsection{Metric Hand Shape and Pose Fitting}
\label{sec:pipe_graphs}

\paragraph{Factor graph optimization.}
We formulate hand reconstruction as factor graph optimization~\cite{dellaert2017factor}, which jointly estimates unknown variables by minimizing residuals from geometric observations and prior constraints.
We use two successive optimization stages: a shape graph that estimates a consistent hand shape across the recording, followed by a pose graph that recovers temporally coherent hand motion with the shape fixed.
Both stages leverage stereo observations to constrain the reconstructed hand geometry.

\paragraph{Shape graph.}
Hand shape remains constant throughout a recording, but monocular estimation suffers from scale--depth ambiguity, and WiLoR~\cite{wilor}'s per-frame shape estimates tend to remain close to the MANO~\cite{mano} mean shape (\cref{sec:supp_hand}).
We therefore estimate a single MANO shape parameter $\beta$ for each hand and hold it fixed during subsequent motion fitting.
The shape graph optimizes $\beta$ by minimizing reprojection errors across both rectified stereo views, using reliable two-view observations sampled throughout the recording.
The known stereo baseline resolves the scale ambiguity, enabling metric hand shape estimation without a separate calibration capture.
Consequently, all clips of the same hand share a consistent metric skeleton (\cref{sec:supp_pipeline}).

\paragraph{Pose graph.}
With the hand shape $\beta$ fixed, we optimize hand motion over each clip using a temporally connected factor graph.
Each node represents the wrist position and 16 joint rotations at a frame.
Unary factors enforce agreement with observed 2D keypoints through reprojection errors in both stereo views and regularize joint rotations toward WiLoR~\cite{wilor} predictions.
Temporal factors encourage smooth motion by penalizing wrist and joint rotation velocities and accelerations.
We weight reprojection errors using keypoint noise estimated from vertical disparities between corresponding keypoints in the rectified stereo views, without requiring ground-truth annotations.
Temporal constraints are evaluated in the world frame defined by the estimated camera trajectory, separating hand motion from camera egomotion.
Frames lacking reliable two-view observations are handled separately by the world temporal graph (\cref{sec:pipe_world}).
The complete optimization objectives are provided in \cref{sec:supp_pipeline}.

\begin{figure*}[t]
\centering
\includegraphics[width=\textwidth]{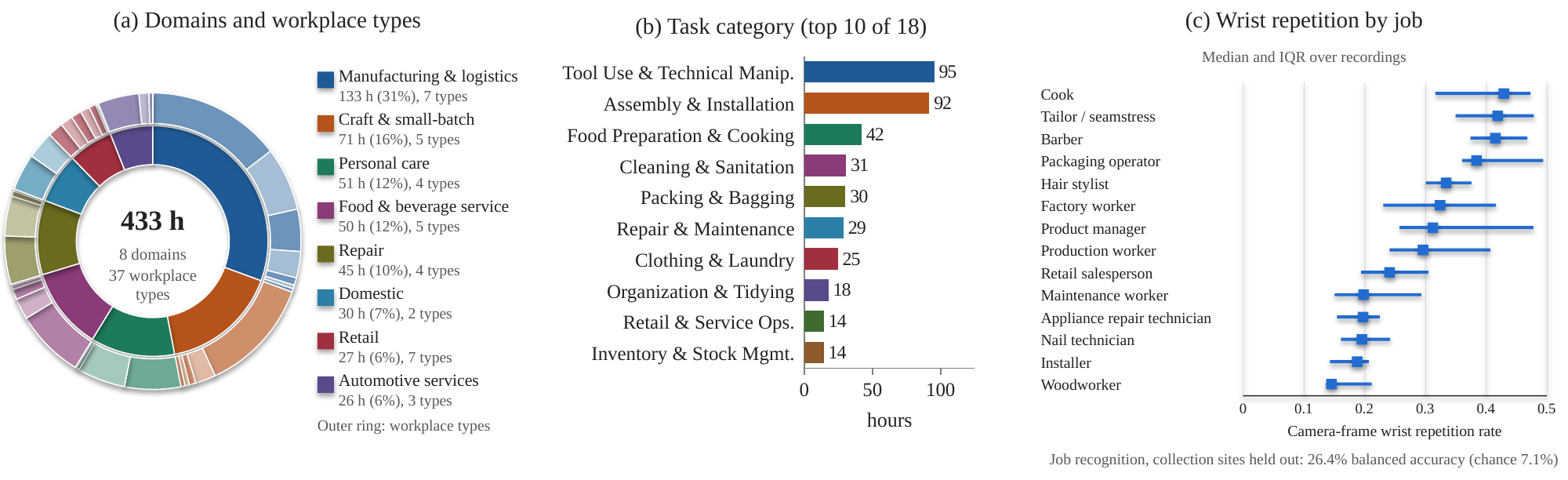}
\vspace{-4mm}
\caption{\textbf{EgoREACH composition and job-specific motion.} (a) Released hours by domain (inner ring) and workplace type (outer ring); (b) hours of the ten largest task categories; (c) wrist repetition by job.}
\vspace{-4mm}
\label{fig:stats}
\end{figure*}

\subsection{Temporal Motion Refinement}
\label{sec:pipe_world}

To obtain smooth and continuous hand motion independent of camera egomotion, we perform temporal refinement in the world coordinate frame defined by the estimated camera trajectory.
We transform the pose-graph estimates into this frame and use them as reliable stereo anchors.
The world temporal graph jointly optimizes three types of frames: those with stereo observations, those with only left-view observations, and those without observations.
This formulation refines stereo-based estimates while recovering hand motion through short gaps in visual evidence.
With the hand shape $\beta$ fixed, we jointly optimize the world-frame wrist position, wrist orientation, and 15 local joint rotations across all frames:
\begin{equation}
\begin{aligned}
L_{\text{world}}={}&\underbrace{\langle\|\mathbf x_t-\mathbf x^{\text{pose}}_t\|^2\rangle_{\rho}}_{\text{stereo anchors}}
+\lambda_m\underbrace{\langle\|R_t-\hat R_t\|^2\rangle_{\rho}}_{\text{monocular prior}}
+E_\text{reproj}^{L}\\
&+\textstyle\sum_{c}\lambda_c\,\langle\|\Delta^4\mathbf c_t\|^2\rangle_{a_t}
+\lambda_\text{acc}E_\text{acc},
\end{aligned}
\label{eq:s07}
\end{equation}
where $\mathbf x_t$ represents the wrist position and joint rotations at frame $t$, $\mathbf x^{\text{pose}}_t$ denotes the corresponding pose-graph estimates, and $\hat R_t$ denotes the WiLoR rotation predictions for $R_t$.
The notation $\langle\cdot\rangle_w$ denotes a weighted average, and each variable is normalized by its estimated noise scale.
Stereo anchors and rotation priors are weighted by per-joint confidence $\rho$, derived from stereo support, reprojection residuals, and occlusion inferred from scene depth.
Frames with only monocular observations lack stereo anchors and are constrained by their left-view reprojection error $E_\text{reproj}^{L}$.

Temporal regularization operates on local joint rotations, cumulative finger chains, and fingertip positions, collectively denoted by $\mathbf c_t$ and weighted by $\lambda_c$.
We penalize their fourth-order temporal differences $\Delta^4\mathbf c_t$ using reliability-dependent weights $a_t$, together with a weak acceleration penalty $E_\text{acc}$ on second-order differences of wrist position and all joint rotations.
By regularizing articulated motion in the world frame, the optimization suppresses temporal jitter without confusing camera movement with hand motion or changing bone lengths.
Gaps between clips are bridged only when supported by consistent left-view observations; otherwise, the corresponding hand motion remains unannotated.
Further details of the gap-bridging criteria are provided in \cref{sec:supp_world}.

\section{The EgoREACH Dataset}
\label{sec:dataset}

By applying StereoREACH to our collected workplace recordings, we construct EgoREACH, a large-scale egocentric manipulation dataset with metric camera and hand trajectories and time-aligned action descriptions.
\Cref{tab:datasets} compares EgoREACH with existing datasets.
All statistics refer to the released episodes.

\paragraph{Scale.}
EgoREACH contains 433 hours in 49,967 episodes from 1,243 recordings captured with 129 devices, with 46.7M stereo frame pairs in total. The episode duration has a median of 13 seconds and a mean of 31 seconds.

\paragraph{Workplaces, tasks, and jobs.}
\emph{Where:} 8 domains, 37 workplace types and 198 scenes (work areas within workplace types, e.g., the repair bench of a phone repair shop).
Manufacturing and logistics lead, with coverage extending to craft, personal care, food and beverage service, repair, domestic work, retail and automotive services (\cref{fig:stats}a).
\emph{What:} the recordings are divided into timed tasks, 9,809 in the released episodes and a median of seven per recording, which fall into 3,703 task types, such as \emph{assemble faucet} or \emph{cut hair}, in 18 task categories led by tool use (95\,h) and assembly (92\,h; \cref{fig:stats}b).
Tasks are divided further into timed steps and, by the language annotation, into atomic actions; tasks and steps are labeled by Gemini~3.8~\cite{gemini} (\cref{sec:supp_capture}).
\emph{Who:} the wearers hold at least 50 jobs in 14 major groups of the Standard Occupational Classification~\cite{soc2018}, led by production (176\,h), and the recordings come from 33 cities in three countries.

\paragraph{Hand annotations.}
At least one hand is annotated in 98.3\% of the frames (episodes require a valid hand at least every 2\,s) and both hands in 72.8\% (left 84.5\%, right 86.6\%), 79.9M annotated hands in total.
Within each released episode, we measure the fraction of annotated hands filled by the world temporal graph; its mean, weighted by episode duration, is 2.3\%.
The hands work close to the camera, at a median wrist depth of 0.33\,m per episode (p10--p90 0.23--0.47\,m).
In personal care a client's hands are often in view as well; only the wearer's hands are annotated. At least 67 recordings (16\,h), mostly in automotive services, show gloved hands.

\paragraph{Hand motion coverage.}
In shared articulation and wrist-trajectory spaces built from the same number of samples per dataset, EgoREACH occupies 524 of 1,000 articulation clusters, second only to ARCTIC~\cite{arctic} among eleven hand datasets, and within 10\,mm it contains a pose for 84.9\% of their hands on average (\cref{tab:diversity,tab:supp_coverage}).
Its wrist trajectories are more confined than those of HOT3D~\cite{hot3d} and ARCTIC~\cite{arctic}, consistent with work at a station after selection removes walking and fast head turns.

\paragraph{Job-specific motion.}
Because the wearers do their own jobs, EgoREACH also shows how hand motion differs between jobs.
Per-job medians differ, for example, in how often the wrist returns to the same place (\cref{fig:stats}c).
We evaluate jobs recorded at three or more collection sites, holding the sites out.
Twenty motion features recognize the job at 26.4\% balanced accuracy, against 7.1\% chance. Methods and per-job results are in \cref{sec:supp_occupation_motion}.

\paragraph{Language.}
Every frame of an episode carries at most one time-aligned description of an atomic action.
A multi-stage Gemini pipeline generates the descriptions from the left video at 3\,fps (\cref{sec:supp_language}), and human annotators review and correct every description against the video (\cref{sec:supp_qa}).
Each description is a short verb-first phrase that names the action and its objects, such as \emph{pick up metal T-fitting from conveyor belt with left hand}, and 60.6\% of them name the acting hand.
The episodes carry 558,106 descriptions, a median of five per episode, covering 93.9\% of the frames and 99.6\% of the episodes.
The descriptions average 10.8 words and 2.6\,s, and 83.8\% of them are unique.
After lemmatization, 474 verbs and 1,203 object nouns occur at least ten times, and the 94 most frequent verbs cover 90\% of the descriptions.

\paragraph{Selection and QA.}
From 609 hours of recordings, we select episodes in which the camera rotation agrees with the gyroscope, the wearer neither walks nor turns the head quickly, and a wearer hand is annotated at least every 2 seconds (\cref{sec:supp_capture}).
All released episodes pass human quality assurance (QA) of the hand annotations, scene labels and action descriptions.

\section{Experiments}
\label{sec:benchmark}

We evaluate the annotation pipeline and the dataset.
For the pipeline, we measure annotation accuracy against a laboratory reference (\cref{sec:validation}).
For the dataset, we test EgoREACH as training data for 3D hand pose estimation (\cref{sec:bench_handpose}) and robot policy pretraining (\cref{sec:bench_vla}).

\subsection{Annotation Accuracy Evaluation}
\label{sec:validation}
\label{sec:lab}
To test whether the annotations are metric and accurate, including camera tracking in hand-object interaction where moving hands and objects cover much of the image, we recorded 11 tabletop manipulation sequences (53\,min) with the same headset model inside a multi-camera capture setup similar to that of HO-Cap~\cite{hocap} (\cref{sec:supp_lab,fig:supp_lab_capture}).
Following the hand annotation pipeline of HO-Cap, we reconstruct the reference hands in the world frame from the exocentric cameras, and we obtain the reference camera pose by tracking an AprilCube~\cite{aprilcube} attached to the headset (\cref{fig:supp_aprilcube}).
We then transform the world-frame hands into the headset camera to obtain the reference hands in the headset view.
We compare our camera trajectories with SLAM systems~\cite{orbslam3,droidslam,cuvslam,droidw} and with HaWoR~\cite{hawor}, which reconstructs camera and hands jointly, and our hands with hand pose estimators given the same ground-truth boxes and handedness.
The latter include EgoHand~\cite{egohand}, a recently released monocular model developed specifically for egocentric hand reconstruction.
Camera errors are RMSEs per recording, averaged over recordings, and hand errors are means over the same 162,953 reference hands. Full metrics and protocols are in \cref{sec:supp_lab}.

\begin{table}[t]
\centering
\footnotesize
\caption{\textbf{Camera pose error against the laboratory reference.}
ORB-SLAM3, DROID-SLAM and cuVSLAM use stereo input; DROID-W and HaWoR are monocular. ATE uses a rigid alignment and ATE$_\text{sim}$ a similarity alignment, whose scale is listed. Errors are averaged over the 11 recordings.
}
\vspace{-2mm}
\label{tab:lab_head}
\begin{adjustbox}{max width=\linewidth}
\begin{tabular}{@{}lcccccc@{}}
\toprule
 & & & & \multicolumn{2}{c}{RPE$_{1s}\downarrow$} & \\
\cmidrule(lr){5-6}
Method & ATE$\downarrow$ & ATE$_\text{sim}\downarrow$ & Rot.$\downarrow$ & Trans. & Rot. & Scale \\
 & (mm) & (mm) & ($^\circ$) & (mm) & ($^\circ$) & (1 = metric) \\
\midrule
ORB-SLAM3~\cite{orbslam3} & 45.6 & 20.1 & 4.92 & 8.4 & 1.40 & 0.695 \\
DROID-SLAM~\cite{droidslam} & 11.1 & 9.9 & 1.62 & 10.1 & 1.51 & 0.930 \\
cuVSLAM~\cite{cuvslam} & 21.6 & 14.9 & 2.82 & 8.3 & 1.40 & 0.860 \\
DROID-W~\cite{droidw} & 32.1 & \textbf{3.7} & \textbf{1.25} & 17.5 & \textbf{1.17} & 0.635 \\
HaWoR~\cite{hawor} & 11.0 & 7.9 & 1.39 & 6.6 & 1.24 & 1.122 \\
\midrule
\textbf{StereoREACH} & \textbf{4.4} & 3.8 & 1.26 & \textbf{3.7} & \textbf{1.17} & \textbf{0.977} \\
\bottomrule
\end{tabular}
\end{adjustbox}
\end{table}

\begin{table}[t]
\centering
\footnotesize
\setlength{\tabcolsep}{2.1pt}
\caption{\textbf{Hand reconstruction against the laboratory reference.} StereoREACH uses stereo video; baselines use monocular input.}
\vspace{-2mm}
\label{tab:lab_hand}
\begin{adjustbox}{max width=\linewidth}
\begin{tabular}{@{}lcccccc@{}}
\toprule
 & \multicolumn{3}{c}{Camera frame} & \multicolumn{3}{c}{Aligned hand} \\
\cmidrule(lr){2-4}\cmidrule(lr){5-7}
Method & MPJPE$\downarrow$ & PCK AUC$\uparrow$ & RTE$\downarrow$ & Root-rel.$\downarrow$ & PA$\downarrow$ & PA scale \\
 & (mm) & (0--50\,mm) & (mm) & (mm) & (mm) & (1 = true size) \\
\midrule
WiLoR~\cite{wilor} & 29.3 & 0.442 & 23.4 & 17.8 & 6.2 & 1.08 \\
\quad + AnyHand~\cite{anyhand} & 38.1 & 0.295 & 31.3 & 18.9 & 5.9 & 1.07 \\
HaMeR~\cite{hamer} & 29.9 & 0.436 & 22.8 & 19.8 & 6.5 & 1.08 \\
\quad + AnyHand~\cite{anyhand} & 27.6 & 0.468 & 21.4 & 17.0 & \textbf{5.3} & 1.07 \\
EgoHand~\cite{egohand} & 21.6 & 0.570 & 19.8 & 19.2 & 7.8 & 1.08 \\
HaWoR~\cite{hawor} & 42.3 & 0.274 & 43.3 & 17.0 & 6.4 & 1.07 \\
\midrule
\textbf{StereoREACH} & \textbf{15.7} & \textbf{0.687} & \textbf{14.7} & \textbf{16.8} & 6.7 & \textbf{0.98} \\
\bottomrule
\end{tabular}
\end{adjustbox}
\end{table}

\paragraph{Camera.}
Our trajectories have the lowest absolute trajectory error (ATE)
among the evaluated systems, 4.4\,mm (\cref{tab:lab_head}). Stereo depth corrects DROID-W's fitted scale from 0.635 to 0.977, while ATE$_\text{sim}$ stays at 3.8 versus 3.7\,mm. DROID-SLAM in stereo mode also has a near-metric scale (0.930) but has larger errors (ATE 11.1\,mm). Our trajectories are thus metric and accurate in these hand-object interaction scenes. Full trajectory results are in \cref{tab:supp_head_full,tab:supp_head}.

\paragraph{Hands.} As shown in \cref{tab:lab_hand}, StereoREACH's mean camera-frame MPJPE is 15.7\,mm, versus 21.6\,mm for EgoHand~\cite{egohand}, the strongest baseline on this metric, and 29.3\,mm for WiLoR~\cite{wilor}, our per-view estimator.
The gain comes from the metric 3D hand position. PA-MPJPE stays within the baselines' range and is 0.5\,mm above WiLoR's, mainly because we use the shared shape (\cref{sec:supp_hand}).
The hands are thus metric and more accurate in camera-frame position than monocular estimators, with comparable articulation.

\subsection{EgoREACH for Hand Pose Estimation}
\label{sec:bench_handpose}

\begin{table}[t]
\centering
\footnotesize
\renewcommand{\arraystretch}{1.12}
\setlength{\tabcolsep}{2.6pt}
\caption{\textbf{Cross-dataset transfer after HaMeR fine-tuning.} Errors in mm.}
\vspace{-2mm}
\label{tab:handpose_crossdata}
\begin{adjustbox}{max width=\linewidth}
\begin{tabular}{@{}l|cc|cc|cc@{}}
\toprule
Added data & \multicolumn{2}{c|}{HOT3D~\cite{hot3d}} & \multicolumn{2}{c|}{ARCTIC~\cite{arctic}} & \multicolumn{2}{c}{H2O~\cite{h2o}} \\
 & Root-rel. & PA & Root-rel. & PA & Root-rel. & PA \\
\midrule
HOT3D~\cite{hot3d} & \multicolumn{2}{c|}{\emph{seen}} & 27.30 & \textbf{9.07} & 19.19 & \textbf{6.54} \\
ARCTIC~\cite{arctic} & \textbf{19.02} & 8.45 & \multicolumn{2}{c|}{\emph{seen}} & \textbf{18.29} & 6.82 \\
\midrule
EgoREACH & 20.91 & \textbf{7.63} & \textbf{25.29} & 9.46 & 18.67 & 6.57 \\
\bottomrule
\end{tabular}
\end{adjustbox}
\par\smallskip
\begin{minipage}{\linewidth}\footnotesize
48k added hands per dataset; identical original-data mix and fine-tuning budget. \emph{seen}: the model is trained on this dataset.
\end{minipage}
\end{table}

\begin{table}[t]
\centering
\footnotesize
\renewcommand{\arraystretch}{1.12}
\setlength{\tabcolsep}{3pt}
\caption{\textbf{Hand pose estimation with and without EgoREACH.} PA-MPJPE in mm.}
\vspace{-2mm}
\label{tab:handpose_std}
\begin{adjustbox}{max width=\linewidth}
\begin{tabular}{@{}l|rrr|r@{}}
\toprule
Model / fine-tuning & HOT3D~\cite{hot3d} & ARCTIC~\cite{arctic} & H2O~\cite{h2o} & Mean \\
\midrule
HaMeR~\cite{hamer}, released & 8.86 & 10.02 & 7.06 & 8.65 \\
\quad original data only & 8.39 & 9.74 & \textbf{6.56} & 8.23 \\
\quad + EgoREACH & \textbf{7.63} & \textbf{9.46} & 6.57 & \textbf{7.89} \\
\midrule
WiLoR~\cite{wilor}, released & \multicolumn{2}{c}{\emph{seen}} & \textbf{6.10} & n/a \\
\quad original data only & \multicolumn{2}{c}{\emph{seen}} & 6.26 & n/a \\
\quad + EgoREACH & \multicolumn{2}{c}{\emph{seen}} & 6.28 & n/a \\
\midrule
EgoHand~\cite{egohand}, released & 8.26 & 8.53 & 6.50 & 7.76 \\
\bottomrule
\end{tabular}
\end{adjustbox}
\par\smallskip
\begin{minipage}{\linewidth}\footnotesize
Fine-tunes share a 10k-step budget. \emph{seen}: the model is trained on this dataset. Mean requires all three benchmarks to be unseen. Bold compares variants within each model family.
\end{minipage}
\end{table}

Beyond annotation accuracy, we evaluate EgoREACH as training data for 3D hand pose estimation through two experiments.
Starting from publicly released HaMeR~\cite{hamer} and WiLoR~\cite{wilor} checkpoints, we fine-tune each model for 10k iterations, using an equal mixture of EgoREACH and the original training data.
Detailed experimental protocols and results are provided in \cref{sec:supp_bench}.

\paragraph{Test sets.}
Evaluation uses egocentric views from H2O~\cite{h2o} (228k hands), ARCTIC~\cite{arctic} (45k hands) and HOT3D~\cite{hot3d} (195k hands), with ground-truth boxes and handedness (\cref{sec:supp_bench}).

\paragraph{Cross-dataset transfer.}
\label{sec:bench_cross}
Following the cross-dataset evaluation of DexYCB~\cite{dexycb}, we ask whether automatically annotated workplace hands are as useful for training as the same number of laboratory motion-capture hands.
We fine-tune HaMeR~\cite{hamer} with 48k hands added from one dataset at a time, keeping the checkpoint and training budget fixed.
The HOT3D hands come from the Aria videos of its seven training participants, the ARCTIC hands from the egocentric view of its eight training subjects, and the EgoREACH hands from left-view frames of our training recordings.
The test sets use other participants and subjects (\cref{sec:supp_bench}).
As shown in \cref{tab:handpose_crossdata}, with PA-MPJPE, the EgoREACH fine-tune has the lowest error on HOT3D, is within 0.03\,mm of the HOT3D fine-tune on H2O and trails it by 0.39\,mm on ARCTIC.
With root-relative MPJPE, it has the lowest error on ARCTIC, and the ARCTIC fine-tune has the lowest error on HOT3D and H2O.
Hand for hand, EgoREACH is thus about as useful for training as laboratory motion-capture data. Detailed results are in \cref{sec:supp_bench}.

\paragraph{Effect of adding EgoREACH.}
\label{sec:bench_anyhand}
Following AnyHand~\cite{anyhand}, we ask whether EgoREACH improves an estimator beyond what its original training data provide.
We compare adding EgoREACH with the released checkpoint and an original-data-only fine-tune using the same architecture and 10k iterations. The latter controls for extra training.

Adding EgoREACH lowers HaMeR's mean PA-MPJPE by 4.2\% relative to the original-data baseline, with gains on HOT3D and ARCTIC and essentially unchanged performance on H2O (\cref{tab:handpose_std}).
EgoHand~\cite{egohand}, trained on 14M images and 126 h of video, has lower PA-MPJPE on ARCTIC~\cite{arctic} and H2O~\cite{h2o}, but our annotations are more accurate in metric camera-frame position (\cref{tab:lab_hand}).
WiLoR shows no gain on its unseen benchmark, H2O, so the benefit is model-dependent.
We also check whether egocentric fine-tuning degrades prediction on exocentric benchmarks: errors remain close to the original-data baselines, with full results in \cref{tab:supp_std_full}.

\subsection{Robot Policy Learning from EgoREACH}
\label{sec:bench_vla}

\paragraph{Pretraining.}
We pretrain robot manipulation policies on human videos and fine-tune them on robot demonstrations. The policy follows the architecture and training recipe of VITRA~\cite{vitra}: a PaliGemma-2 (3B)~\cite{paligemma2} backbone with a diffusion-transformer~\cite{dit} action head. Each training sample is an anchor frame, from which the policy takes the egocentric image, language instruction and hand state and predicts a chunk of 16 actions of wrist pose and MANO~\cite{mano} joint angles for both hands.
We compare two sources of human pretraining data with the same number of anchor frames (3.29M):  a 60\,h subset of EgoREACH, and EgoDex~\cite{egodex} frames sampled across its tasks with its original language annotations and its ARKit~\cite{arkit} hand joints fitted to MANO (\cref{sec:supp_vla}). Both variants start from the same PaliGemma-2 weights with a freshly initialized action head, so the pretraining data is the only difference. As a reference, we also fine-tune the released VITRA-VLA-3B checkpoint, pretrained on about 1M episodes of human videos.

\paragraph{Fine-tuning and evaluation.}
Each pretrained model is then fine-tuned on the same 100 teleoperated demonstrations per task and evaluated on the six DexJoCo~\cite{dexjoco} tasks used by SpatialDex~\cite{spatialdex} in two conditions: \emph{Standard}, which matches the demonstrations, and \emph{Distractors}, which adds up to four movable objects from other DexJoCo tasks at test time (\cref{sec:supp_vla}).

\paragraph{Results.}
All three models perform comparably under Standard, but EgoREACH pretraining improves robustness to unseen distractors (\cref{tab:vla}).
The EgoREACH-pretrained model achieves 38.3\% average success, outperforming EgoDex (30.5\%) and VITRA (29.6\%) by 7.8 and 8.7 percentage points, respectively.
The improvements are most pronounced on microwave and hammer, while EgoDex performs better on fold; pick and assembly remain near zero for all models under distractors.

\begin{table}[t]
\centering
\footnotesize
\setlength{\tabcolsep}{4pt}
\caption{\textbf{Success rate (\%) after fine-tuning on 100 robot demonstrations per task.} Standard: DexJoCo setting, 100 episodes. Distractors: up to four unseen distractors, the same 100 initial states as Standard, each with three independent distractor placements (300 episodes). EgoDex and EgoREACH share the initialization and recipe. Bold marks the best model for each task within each condition.}
\vspace{-2mm}
\label{tab:vla}
\begin{adjustbox}{max width=\linewidth}
\begin{tabular}{@{}lccc|ccc@{}}
\toprule
 & \multicolumn{3}{c|}{Standard} & \multicolumn{3}{c}{Distractors} \\
\cmidrule(lr){2-4}\cmidrule(lr){5-7}
Task & VITRA~\cite{vitra}$^\dagger$ & EgoDex~\cite{egodex} & EgoREACH & VITRA~\cite{vitra}$^\dagger$ & EgoDex~\cite{egodex} & EgoREACH \\
\midrule
Microwave & 71.0 & \textbf{75.0} & 71.0 & 51.0 & 40.7 & \textbf{62.3} \\
Hammer    & 78.0 & \textbf{79.0} & 78.0 & 34.0 & 37.7 & \textbf{62.3} \\
Water     & 86.0 & 83.0 & \textbf{98.0} & 87.0 & 82.3 & \textbf{92.0} \\
Fold      & 48.0 & \textbf{58.0} & 56.0 & 2.3  & \textbf{19.7} & 10.0 \\
Pick      & \textbf{66.0} & 63.0 & 65.0 & \textbf{2.7} & 0.3 & 0.0 \\
Assembly  & 3.0  & 2.0  & \textbf{9.0} & 0.3 & 2.3 & \textbf{3.3} \\
\midrule
Mean      & 58.7 & 60.0 & \textbf{62.8} & 29.6 & 30.5 & \textbf{38.3} \\
\bottomrule
\end{tabular}
\end{adjustbox}
\\[2pt]
{\scriptsize $^\dagger$Released VITRA-VLA-3B checkpoint, pretrained on about 1M episodes.}
\end{table}

\section{Conclusion}
\label{sec:conclusion}

We introduced EgoREACH, a large-scale egocentric dataset capturing natural human manipulation across 37 workplace types and 8 domains, comprising 433 hours of stereo video and 49,967 episodes.
Using our automatic annotation pipeline, StereoREACH, we provide stereo depth, metric camera and 3D hand trajectories, and time-aligned atomic-action descriptions.
The resulting annotations enable analysis of job-specific hand motion patterns, while independent laboratory validation demonstrates the geometric accuracy of StereoREACH.
Downstream experiments further demonstrate the use of EgoREACH for 3D hand pose estimation and robot policy pretraining, including improved robustness to unseen distractors.

\paragraph{Limitations and future work.}
EgoREACH does not cover the full diversity of real-world manipulation.
StereoREACH can produce missing or inaccurate annotations under occlusion, motion blur, or camera tracking errors, especially when others’ hands are present.
Geometric validation is limited to tabletop laboratory tasks, and robot experiments are simulation-based.
Future work will improve annotation robustness, expand dataset coverage, and explore real-world robot learning and world modeling applications.

\section*{Acknowledgments}

Yu Xiang acknowledges support from the National Science
Foundation (NSF) under Grant No. 2520553 and the
NVIDIA Academic Grant Program.

{
    \small
    \bibliographystyle{ieeenat_fullname}
    \bibliography{main}
}

\clearpage
\setcounter{page}{1}
\setcounter{topnumber}{4}\setcounter{dbltopnumber}{3}\setcounter{bottomnumber}{2}\setcounter{totalnumber}{6}
\renewcommand{\topfraction}{0.9}\renewcommand{\dbltopfraction}{0.9}\renewcommand{\bottomfraction}{0.6}\renewcommand{\textfraction}{0.1}
\renewcommand{\floatpagefraction}{0.75}\renewcommand{\dblfloatpagefraction}{0.75}
\makeatletter
\setlength{\@dblfptop}{0pt}
\setlength{\@dblfpsep}{14pt}
\makeatother
\setcounter{section}{0}
\renewcommand{\thesection}{S\arabic{section}}
\renewcommand{\theHsection}{supp.\arabic{section}}
\renewcommand{\thepage}{S\arabic{page}}
\renewcommand{\thetable}{S\arabic{table}}
\renewcommand{\thefigure}{S\arabic{figure}}
\renewcommand{\theHtable}{supp.\arabic{table}}
\renewcommand{\theHfigure}{supp.\arabic{figure}}
\setcounter{table}{0}
\setcounter{figure}{0}

\twocolumn[{%
  \centering
  \Large
  \textbf{\thetitle}\\
  \vspace{0.5em}Supplementary Material \\
  \vspace{1.0em}
  \begin{minipage}{\textwidth}
    \centering
    \normalsize
    \includegraphics[width=\textwidth]{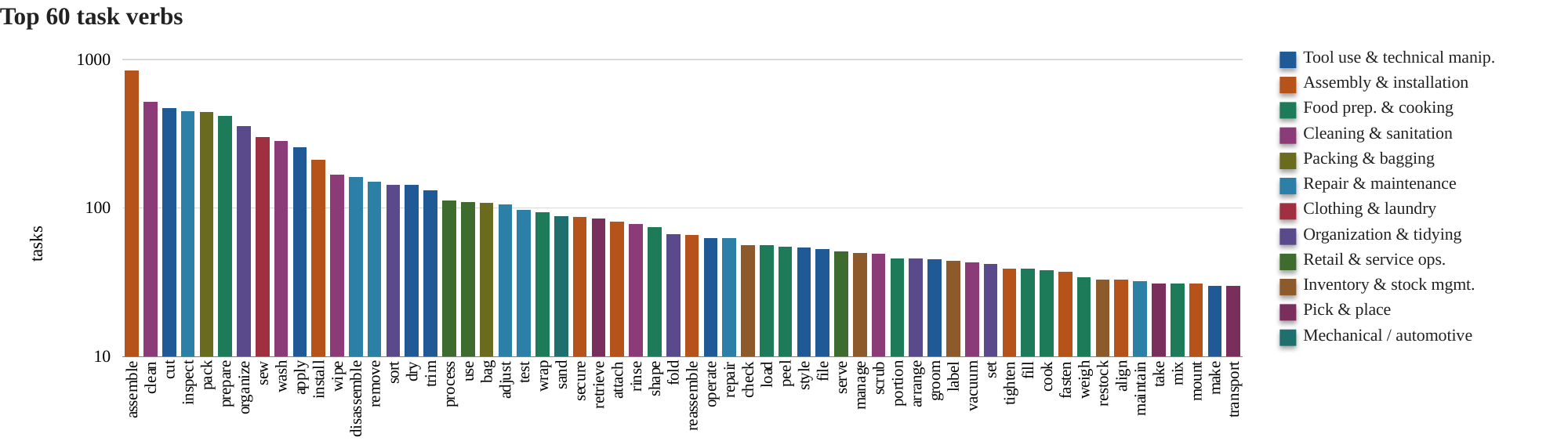}
    \captionsetup{hypcap=false}
    \captionof{figure}{\textbf{Task-verb frequencies.} Number of tasks for the 60 most frequent verbs, on a logarithmic scale. Colors mark each verb's most frequent task category.}
    \label{fig:supp_verbs}
  \end{minipage}\par
  \vspace{1.0em}
}]

\section{Data collection and curation}
\label{sec:supp_capture}

\paragraph{Ethics review and consent.}
All wearers signed a written informed-consent agreement before recording and have the right to withdraw their data.
The released data contain only hand--object interactions. Faces, license plates and other sensitive information in view are blurred, so the release contains no personally identifiable information.
The collection falls outside the scope of institutional review board review.

\paragraph{Personal information.}
The jobs and cities in the main paper were recorded at collection and are reported only in aggregate.

\paragraph{Recording device and calibration.}
The headset pairs two hardware-synchronized fisheye RGB cameras ($1920{\times}1080$ at 30\,fps) with a 6-axis IMU. The IMU records at 200\,Hz, or about 470\,Hz for 133 released recordings. Each recording includes calibration for its cameras and IMU, using the Kannala--Brandt model~\cite{kannalabrandt2006} for the fisheye lenses. The calibrated baseline ranges from 61.3 to 69.7\,mm (median 62.5\,mm) and sets the physical scale for stereo reconstruction. The released recordings were captured from June to September 2026 using 129 devices.

\paragraph{Tasks and task types.}
Gemini~3.8~\cite{gemini} divides each recording into timed tasks, each with a free-text label and one of 18 task categories, and each task into timed steps.
The 9,809 tasks that overlap released episodes carry 8,645 distinct labels, almost one per task.
We normalize them in two passes with Gemini~3.8.
The first pass rewrites every label as a verb--object phrase, dropping tools, locations and manner (\emph{trim and peel garlic} becomes \emph{peel garlic}, \emph{artificial tip application} becomes \emph{apply artificial nail}).
The second merges synonymous phrases within each task category.
This yields 3,703 task types with 344 verbs and 1,662 objects.
As shown in \cref{fig:supp_verbs}, the ten most frequent verbs cover 44\% of the tasks and the sixty most frequent cover 81\%.

\begin{figure*}[!tp]
\centering
\includegraphics[width=\textwidth]{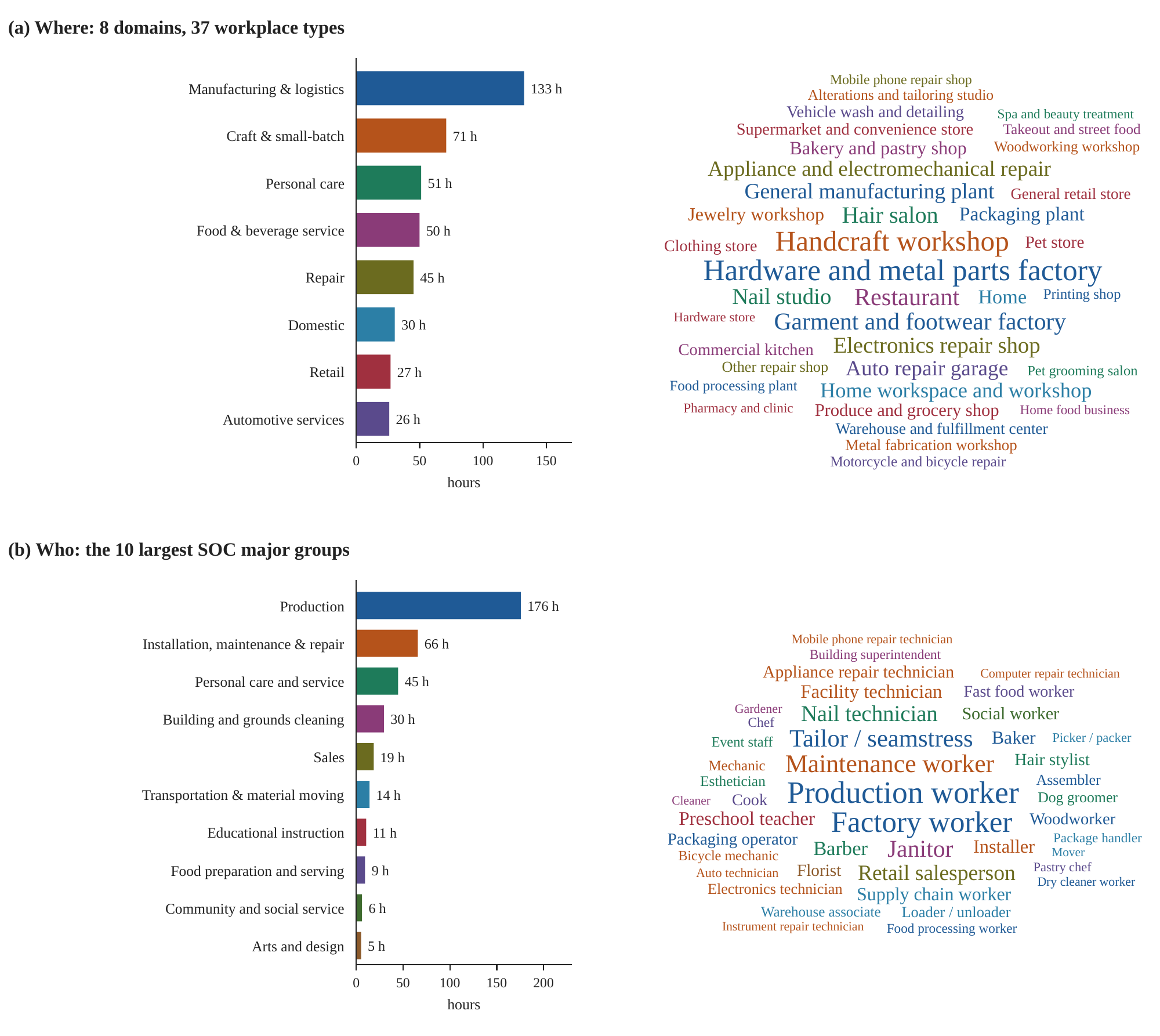}
\caption{\textbf{Workplace (a) and job (b) composition in EgoREACH (433\,h).} Bars give released hours per group; word size grows with hours, and word colors match the groups in each panel's bar chart.}
\label{fig:supp_taxonomy}
\end{figure*}

\paragraph{Episode selection.}
We screen the recordings with Gemini Robotics-ER~\cite{geminirobotics}.
A workday recording contains walking between stations, idle stretches and moments without hands.
Episode selection starts from 609.1\,h of recordings with valid stereo; the rules in \cref{tab:episodes} are applied sequentially, and its percentages use this duration as their denominator.
We cut each recording into episodes. An episode is a maximal stretch in which the head pose agrees with the gyroscope and is physically plausible, the wearer does not walk, the head does not turn faster than 60$^\circ$/s for more than 0.5\,s, and a valid hand is seen at least every 2\,s.
We drop episodes shorter than 5\,s.
For the gyroscope check, we integrate the gyroscope over non-overlapping 0.5\,s windows and cut every window in which the integrated rotation differs from the estimated camera rotation over the same interval by more than 5$^\circ$.
Because SLAM trajectories can drift in roll and pitch on long recordings with much head rotation, we then re-align each episode to gravity with its own median accelerometer direction.
If the residual spread still exceeds 5$^\circ$, we split the episode in halves (down to 5\,s) or drop it.

\subsection{Human QA}
\label{sec:supp_qa}
Human QA checks the pose and language annotations against the video.
For poses, it checks for incorrect hand assignments and missed wearer hands, and verifies that projected 2D keypoints align with visually identifiable joints.
Hand poses that fail these checks are removed from the release.
For language, it checks whether scene labels match the recorded activity and whether each action description names the action, the objects and the acting hand seen in the video, and corrects them where they differ.
We evaluate metric 3D accuracy in \cref{sec:validation}.

\begin{table}[!htbp]
\centering
\footnotesize
\setlength{\tabcolsep}{4pt}
\caption{\textbf{Episode selection and retention.}}
\label{tab:episodes}
\begin{adjustbox}{max width=\linewidth}
\begin{tabular}{@{}lr@{}}
\toprule
Rule (frames removed) & Time (\%) \\
\midrule
Head pose inconsistent with gyro or implausible & $-$3.2 \\
Walking (speed $>$0.5\,m/s or step-frequency IMU energy) & $-$4.4 \\
Head turning $>$60$^\circ$/s for $>$0.5\,s & $-$3.1 \\
No valid hand for $>$2\,s & $-$9.5 \\
Episode shorter than 5\,s & $-$6.3 \\
Gravity residual $>$5$^\circ$ after per-episode fix & $-$2.5 \\
\midrule
Released: 49,967 episodes & 71.1 \\
\bottomrule
\end{tabular}
\end{adjustbox}
\end{table}

\section{StereoREACH details}
\label{sec:supp_pipeline}

\paragraph{Synchronization, rectification and stereo depth.}
We pair the stereo frames by timestamp and retain pairs with continuous IMU coverage. Rectification uses the left camera as reference, preserves its intrinsics and retains pixels supported by both views. Fast-FoundationStereo~\cite{fastfoundationstereo}, distilled from FoundationStereo~\cite{foundationstereo}, estimates disparity $\delta$ for each pair. We convert it to metric depth as $z=f_x b/\delta$, where $f_x$ is the rectified focal length in pixels and $b$ is the calibrated baseline.

\paragraph{Camera trajectory.}
We run DROID-W~\cite{droidw} as one streaming pass over the left view, and replace its monocular depth prior by the stereo depth, as a prior on the inverse depth $d_i$ of every keyframe in every bundle adjustment:
\begin{equation}
\begin{aligned}
E_\text{BA}={}&\sum_{(i,j)}\sum_{\mathbf p}\omega_{ij}(\mathbf p)\big\|\mathbf p^*_{ij}(\mathbf p)-\Pi\big(T_jT_i^{-1}\Pi^{-1}(\mathbf p,d_i(\mathbf p))\big)\big\|^2\\
&+\gamma\sum_{i,\mathbf p}m_i(\mathbf p)\big(d_i(\mathbf p)-1/z^\text{st}_i(\mathbf p)\big)^2,
\end{aligned}
\label{eq:ba}
\end{equation}
where $(i,j)$ runs over the edges of the frame graph, $T_i$ is the world-to-camera pose of keyframe $i$, $\Pi$ and $\Pi^{-1}$ project and back-project, $\mathbf p^*_{ij}(\mathbf p)$ is the correspondence of $\mathbf p$ in keyframe $j$ predicted by the flow update, $\omega$ combines DROID's confidence with DROID-W's dynamic-region uncertainty, $z^{\mathrm{st}}_i$ is the stereo depth, $m_i$ masks pixels without valid stereo depth, and $\gamma$ weights the depth prior.
Roll and pitch are aligned to gravity with the accelerometer at the start of each recording and again in each episode (\cref{sec:supp_capture}).

\paragraph{The wearer's hands.}
We first pair same-handedness detections of the two views one-to-one by their vertical disparity, and group near-identical detections of opposite handedness as hypotheses of one physical hand.
We then triangulate each pair to a palm position (the median of the wrist and the five MCP joints, which finger articulation does not move).
At track initialization and when candidates score similarly, a soft prior favors palms 0.12--1.20\,m in front of the camera and on the side of the body that matches the hand.
We reject candidates whose wrist would move faster than 3\,m/s in the world frame of the camera trajectory.
Finally, we track forward and backward in time and, where the two passes disagree, keep the pair with the lower prior and quality cost.

\paragraph{Clips.}
A frame supports a two-view fit when the hand is confidently detected in both views with enough joints, including a wrist or MCP joint, inside the image. A gap of ten or more frames without such support ends a clip, and clips shorter than 30 frames are discarded.

\paragraph{Shape graph.}
We solve the shape graph once per hand and recording. It uses frames spread over the recording on which the WiLoR estimates of the two views agree best after rigid alignment. Its objective is the two-view reprojection term of \cref{eq:s06}, together with a loose prior toward WiLoR's rotations and the MANO shape prior on $\beta$. It has no temporal terms, so these frames are coupled only through the shared $\beta$.
We measure the articulation error caused by freezing this shape in \cref{sec:supp_hand}.

\paragraph{Pose graph.}
For each hand and clip, the unknowns are the MANO rotations $\{R_{t,k}\}_{k=0}^{15}$ and the wrist position $\mathbf w_t$ in the left camera frame for every frame $t$, with $\beta$ fixed.
MANO forward kinematics gives the 21 keypoints $\mathbf X_{t,j}=\mathbf w_t+M_h\,\mathbf q_j(R_t,\beta)$ ($M_h$ mirrors the left hand), which project into the rectified views as $\pi_L(\mathbf X)=(f_x\tfrac{X}{Z}+c_x,\,f_y\tfrac{Y}{Z}+c_y)$ and $\pi_R(\mathbf X)=\pi_L(\mathbf X-b\,\mathbf e_x)$.
We minimize
\begin{equation}
\begin{aligned}
E_{\text{pose}}={}&\sum_{t,j}\sum_{v\in\{L,R\}}\frac{1}{\tilde\sigma_{t,j}^{2}}\psi_{\kappa_j}\!\big(\pi_v(\mathbf X_{t,j})-\tilde{\mathbf u}^v_{t,j}\big)
\\
&+\sum_{t,k}\frac{\|\mathrm{Log}(\hat R_{t,k}^\top R_{t,k})\|^2}{\sigma_{p,k}^2}\\
&+\sum_t g_t^2\Big[\sum_k\frac{\|\boldsymbol\nu_{t,k}\|^2}{\sigma_{v}^2}+\frac{\|\mathbf p_{t+1}-\mathbf p_t\|^2}{\sigma_{v,\text{tr}}^2}\Big]\\
&+\sum_t g_t'^2\Big[\sum_k\frac{\|\boldsymbol\nu_{t+1,k}-\boldsymbol\nu_{t,k}\|^2}{\sigma_{a}^2}+\frac{\|\Delta^2\mathbf p_t\|^2}{\sigma_{a,\text{tr}}^2}\Big],
\end{aligned}
\label{eq:s06}
\end{equation}
where the first sum runs over the keypoints observed in each view, $\tilde{\mathbf u}^v_{t,j}$ are WiLoR's 2D keypoints in view $v$, $\psi_{\kappa_j}$ is a Huber loss on each pixel coordinate with threshold $\kappa_j$ proportional to the measured keypoint noise of joint $j$, $\hat R$ are WiLoR's rotations, and $\Delta^2$ is the second difference.
The temporal terms are expressed in the world frame of the camera trajectory: with the camera-to-world pose $(R^{\mathrm{wc}}_t,\mathbf t^{\mathrm{wc}}_t)$, the wrist position is $\mathbf p_t=R^{\mathrm{wc}}_t\mathbf w_t+\mathbf t^{\mathrm{wc}}_t$ and its orientation $R^{\mathrm w}_{t,0}=R^{\mathrm{wc}}_tR_{t,0}$, while the finger rotations $R_{t,k}$, $k\ge1$, are relative to their parent joint and do not depend on the coordinate frame.
The geodesic velocity is $\boldsymbol\nu_{t,k}=\mathrm{Log}(R_{t,k}^\top R_{t+1,k})$ for the fingers and $\boldsymbol\nu_{t,0}=\mathrm{Log}\big((R^{\mathrm w}_{t,0})^\top R^{\mathrm w}_{t+1,0}\big)$ for the wrist.

\paragraph{Noise measured per recording.}
In a rectified pair a keypoint must lie on the same row in both views, so the robust spread of the vertical disparity measures the keypoint noise of each recording, hand and joint.
Where WiLoR's two views disagree after rigid alignment, $\tilde\sigma_{t,j}$ inflates this noise by the disagreement and the gains $g_t,g'_t$ tighten the temporal prior.
We measure the pose-prior scales $\sigma_{p,k}$, one for the wrist rotation and one for the finger rotations, from the residual between WiLoR and a first fit.
The temporal scales and the remaining weights and thresholds are shared across recordings.

\subsection{World temporal graph}
\label{sec:supp_world}
The monocular prior in \cref{eq:s07} uses WiLoR's rotations from the left view.
WiLoR predicts the wrist orientation $\hat R_{t,0}$ in the camera frame, and we rotate it into the world frame as $R^{\mathrm{wc}}_t\hat R_{t,0}$, as for the pose-graph wrist in \cref{eq:s06}.
The finger rotations are relative to their parent joint and enter the prior unchanged.
We bridge a gap between two clips only when solved frames bracket it, the left view observes the hand throughout the gap except for runs shorter than ten frames, and the median left-view reprojection error of the bridged frames is at most the 99.5th percentile of the recording's pose-graph reprojection errors. Otherwise, we leave the hand unannotated.

\section{Reference capture and annotation validation}
\label{sec:supp_lab}
\begin{figure*}[!tp]
\centering
\includegraphics[width=\linewidth]{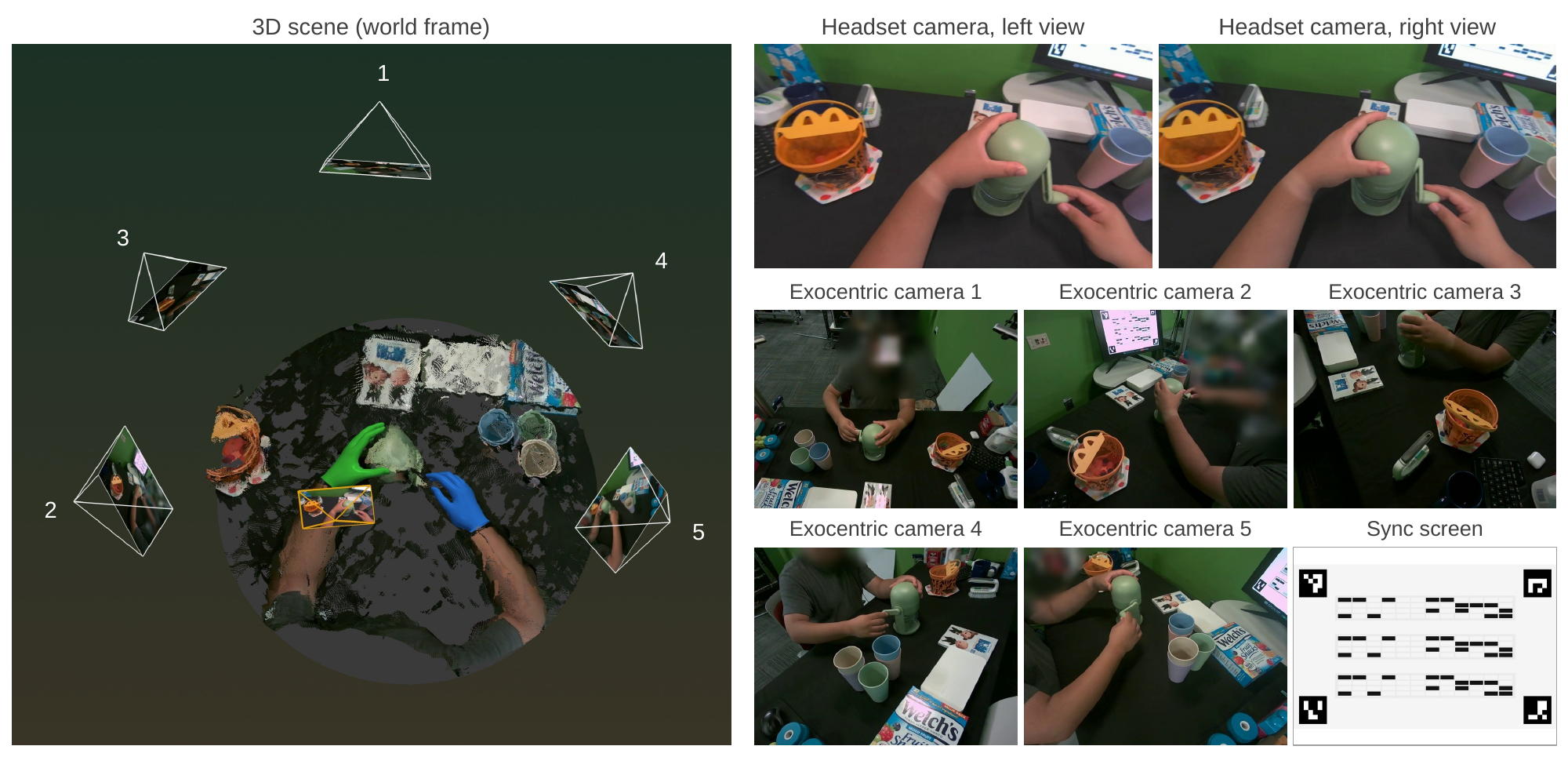}
\caption{\textbf{Laboratory reference capture at one instant.} Left: the world frame of the capture rig with the five exocentric RGB-D cameras (1--5, shown with their images), the headset camera (orange), the color point cloud fused from the exocentric depth, and the reference MANO hands (left green, right blue). Right: the headset stereo pair and the five exocentric images of the same instant, and the pattern shown on the sync screen. Faces are blurred.}
\label{fig:supp_lab_capture}
\end{figure*}

\begin{figure}[!tbp]
\centering
\includegraphics[width=0.8\linewidth]{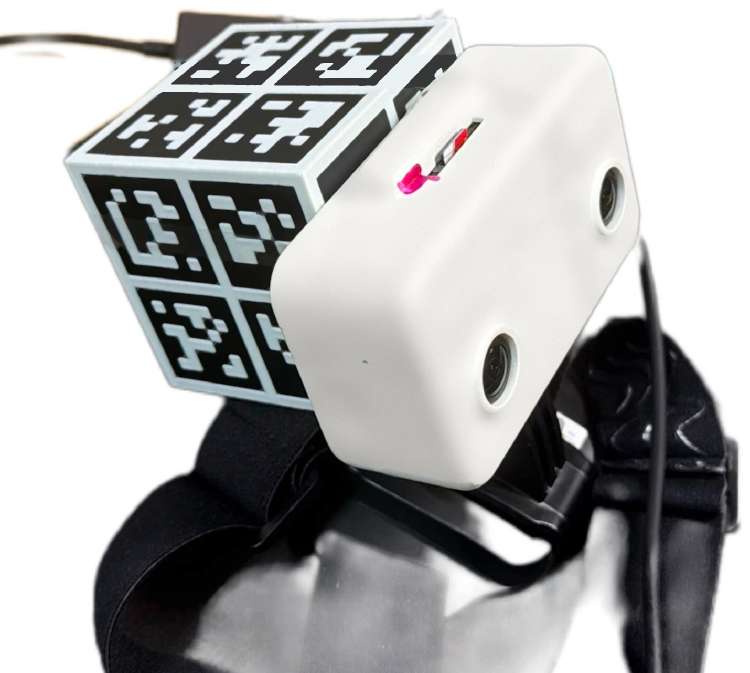}
\caption{\textbf{AprilCube on the headset.} The cube is rigidly attached to the stereo camera, and tracking it gives the reference camera pose.}
\label{fig:supp_aprilcube}
\end{figure}

\paragraph{Reference capture.}
We use the multi-camera capture setup of HO-Cap~\cite{hocap}, with five static Intel RealSense D455 RGB-D cameras around a table, and replace its HoloLens with the head-mounted stereo RGB camera used for EgoREACH, to which an AprilCube is rigidly attached (\cref{fig:supp_lab_capture}).
The headset is synchronized with the exocentric cameras by a sync code shown on a monitor in the scene.
\emph{Camera ground truth} comes from the AprilCube, which is calibrated to the headset camera and tracked with FoundationPose~\cite{foundationpose}, and AprilTag PnP corrects the track (\cref{fig:supp_aprilcube}).
\emph{Hand ground truth} starts from 2D hand keypoints in every exocentric view, obtained with the same scheme as WiLoR's dataset annotation~\cite{wilor}; following HO-Cap~\cite{hocap}, they are triangulated and fitted with MANO using each subject's calibrated shape in the world frame, and the ego-view keypoints are obtained by projecting these hand poses into the headset cameras.
The capture comprises 11 recordings of tabletop manipulation, 53 minutes and 96,013 stereo frames.


\paragraph{Setup.}
We compare the camera trajectories of StereoREACH with stereo ORB-SLAM3~\cite{orbslam3}, DROID-SLAM~\cite{droidslam} in stereo mode, cuVSLAM~\cite{cuvslam} in SLAM mode, the original monocular DROID-W~\cite{droidw}, and HaWoR~\cite{hawor}.
ORB-SLAM3 and cuVSLAM run on the raw fisheye frames downscaled to $960{\times}540$ with the device calibration, in stereo-only mode.
The original DROID-W runs on our rectified left frames at $640{\times}360$ with its released in-the-wild configuration, and HaWoR runs its released pipeline on our rectified left frames with their focal length.
DROID-SLAM runs its released stereo evaluation settings on our rectified stereo frames at $640{\times}360$, and we rescale its trajectory from its fixed 0.1\,m stereo baseline to the calibrated baseline.

\paragraph{Metrics.}
We align each trajectory to the reference by one rigid transformation per recording (no scale) and report the absolute trajectory error (ATE) and rotation error as RMSEs per recording, averaged over the recordings.
ATE$_\text{sim}$ uses a similarity alignment, and the scale of this alignment (1 for a metric trajectory) is averaged over the recordings.
The relative pose error (RPE) compares motions over 1\,s and 10\,s windows inside episodes (RMSE, translation and rotation).

\paragraph{Results.}
\Cref{tab:supp_head_full} reports all camera metrics, and \cref{tab:supp_head} the ATE and rotation error of each recording.
StereoREACH has the lowest or tied-lowest ATE on every recording except recording 1, where HaWoR is 0.1\,mm lower. Its ATE stays between 3.2 and 7.9\,mm, whereas every baseline exceeds 30\,mm on at least one recording.

\begin{table*}[!tp]
\centering
\footnotesize
\setlength{\tabcolsep}{5pt}
\caption{\textbf{Camera pose error against the laboratory reference, all metrics.}}
\label{tab:supp_head_full}
\begin{tabular}{@{}lcccccccc@{}}
\toprule
 & & & & \multicolumn{2}{c}{RPE$_{1s}\downarrow$} & \multicolumn{2}{c}{RPE$_{10s}\downarrow$} & \\
\cmidrule(lr){5-6}\cmidrule(lr){7-8}
Method & ATE$\downarrow$ & ATE$_\text{sim}\downarrow$ & Rot.$\downarrow$ & Trans. & Rot. & Trans. & Rot. & Scale \\
 & (mm) & (mm) & ($^\circ$) & (mm) & ($^\circ$) & (mm) & ($^\circ$) & (1 = metric) \\
\midrule
ORB-SLAM3~\cite{orbslam3} & 45.6 & 20.1 & 4.92 & 8.4 & 1.40 & 23.9 & 2.70 & 0.695 \\
DROID-SLAM~\cite{droidslam} & 11.1 & 9.9 & 1.62 & 10.1 & 1.51 & 15.2 & 2.11 & 0.930 \\
cuVSLAM~\cite{cuvslam} & 21.6 & 14.9 & 2.82 & 8.3 & 1.40 & 16.4 & 2.15 & 0.860 \\
DROID-W~\cite{droidw} & 32.1 & \textbf{3.7} & \textbf{1.25} & 17.5 & \textbf{1.17} & 35.6 & \textbf{1.59} & 0.635 \\
HaWoR~\cite{hawor} & 11.0 & 7.9 & 1.39 & 6.6 & 1.24 & 11.4 & 1.63 & 1.122 \\
\midrule
\textbf{StereoREACH} & \textbf{4.4} & 3.8 & 1.26 & \textbf{3.7} & \textbf{1.17} & \textbf{5.0} & 1.60 & \textbf{0.977} \\
\bottomrule
\end{tabular}
\end{table*}
\begin{table*}[!tp]
\centering
\footnotesize
\setlength{\tabcolsep}{6pt}
\caption{\textbf{Camera trajectory error for each reference recording.}}
\label{tab:supp_head}
\begin{tabular}{@{}lcccccc@{}}
\toprule
Rec. & \makecell{ORB-SLAM3~\cite{orbslam3}} & \makecell{DROID-SLAM~\cite{droidslam}} & \makecell{cuVSLAM~\cite{cuvslam}} & \makecell{DROID-W~\cite{droidw}} & \makecell{HaWoR~\cite{hawor}} & \makecell{\textbf{StereoREACH}} \\
 & ATE / Rot.$\downarrow$ & ATE / Rot.$\downarrow$ & ATE / Rot.$\downarrow$ & ATE / Rot.$\downarrow$ & ATE / Rot.$\downarrow$ & ATE / Rot.$\downarrow$ \\
 & (mm / $^\circ$) & (mm / $^\circ$) & (mm / $^\circ$) & (mm / $^\circ$) & (mm / $^\circ$) & (mm / $^\circ$) \\
\midrule
1 & 4.9 / 1.10 & 5.6 / 1.18 & 12.7 / 1.54 & 32.5 / \textbf{1.08} & \textbf{4.1} / 1.14 & 4.2 / 1.15 \\
2 & 198.3 / 18.79 & 54.6 / 4.29 & 38.0 / 3.61 & 34.4 / 1.50 & 32.3 / 2.59 & \textbf{7.9} / \textbf{1.22} \\
3 & 105.7 / 7.34 & 11.7 / 1.47 & 8.7 / 1.53 & 22.5 / \textbf{1.27} & 9.8 / 1.29 & \textbf{3.2} / 1.32 \\
4 & 66.5 / 4.87 & 12.9 / 1.66 & 11.2 / 1.48 & 32.6 / \textbf{1.13} & 7.7 / 1.25 & \textbf{4.7} / 1.16 \\
5 & 23.9 / 3.03 & 4.1 / 1.59 & 10.1 / 1.74 & 37.0 / 1.57 & 7.9 / \textbf{1.53} & \textbf{3.6} / 1.63 \\
6 & 5.2 / \textbf{1.42} & 3.5 / 1.46 & 8.8 / 1.55 & 28.7 / 1.43 & 8.1 / 1.43 & \textbf{3.4} / 1.46 \\
7 & 6.1 / 1.20 & \textbf{3.3} / 1.17 & 10.0 / 1.24 & 25.6 / \textbf{1.16} & 11.5 / \textbf{1.16} & \textbf{3.3} / 1.18 \\
8 & 30.5 / 2.42 & 4.2 / 1.19 & 11.2 / 1.51 & 36.9 / \textbf{1.15} & 7.0 / \textbf{1.15} & \textbf{3.5} / \textbf{1.15} \\
9 & 5.5 / 1.44 & 9.7 / 1.61 & 102.2 / 14.28 & 30.9 / \textbf{1.40} & 9.8 / 1.53 & \textbf{5.4} / 1.42 \\
10 & 43.1 / 11.44 & 8.0 / 1.24 & 9.3 / 1.24 & 25.7 / \textbf{1.14} & 9.5 / 1.36 & \textbf{4.3} / 1.15 \\
11 & 12.1 / 1.07 & 4.8 / 0.95 & 15.3 / 1.31 & 45.8 / \textbf{0.87} & 13.6 / 0.92 & \textbf{4.5} / 0.99 \\
\bottomrule
\end{tabular}
\end{table*}

\subsection{Hand pose}
\label{sec:supp_hand}

\paragraph{Setup.}
We score the same 162,953 hands for every method, from frames of the 11 recordings in which all 21 reference joints project into the left image.
We compare with the single-image methods WiLoR~\cite{wilor}, HaMeR~\cite{hamer}, their AnyHand fine-tunes~\cite{anyhand} and EgoHand~\cite{egohand}, and with the video method HaWoR~\cite{hawor}.
All methods receive ground-truth hand boxes and handedness, so that reconstruction is evaluated independently of detection; each crops the box with its own released preprocessing.
To compare EgoHand with MANO references, we transfer its predicted SOMA-Hand surface to MANO topology with SOMA-X~\cite{soma2026}, fit a MANO mesh to the transferred surface and take the 21 landmarks of the fitted mesh.
For hand shape, we compare each hand with the reference shape calibrated from the exocentric cameras.

\paragraph{Metrics.}
Joints are compared in the left camera frame without any alignment (MPJPE), after removing the wrist (root-relative) and after a per-hand similarity transform (PA-MPJPE), whose scale factor is the PA scale (1 when the predicted hand has the true size).
PCK AUC is the area under the camera-frame 3D PCK curve over 0--50\,mm, and RTE is the camera-frame wrist position error.
For hand shape, bone error is the mean absolute error of the 20 bone lengths, and the PA scale is computed with both shapes in the MANO rest pose. Length bias is the signed wrist-to-middle-fingertip length error, positive when too long. We report medians over the 11 recordings and two hands.

\begin{figure*}[!tp]
\centering
\includegraphics[width=\textwidth]{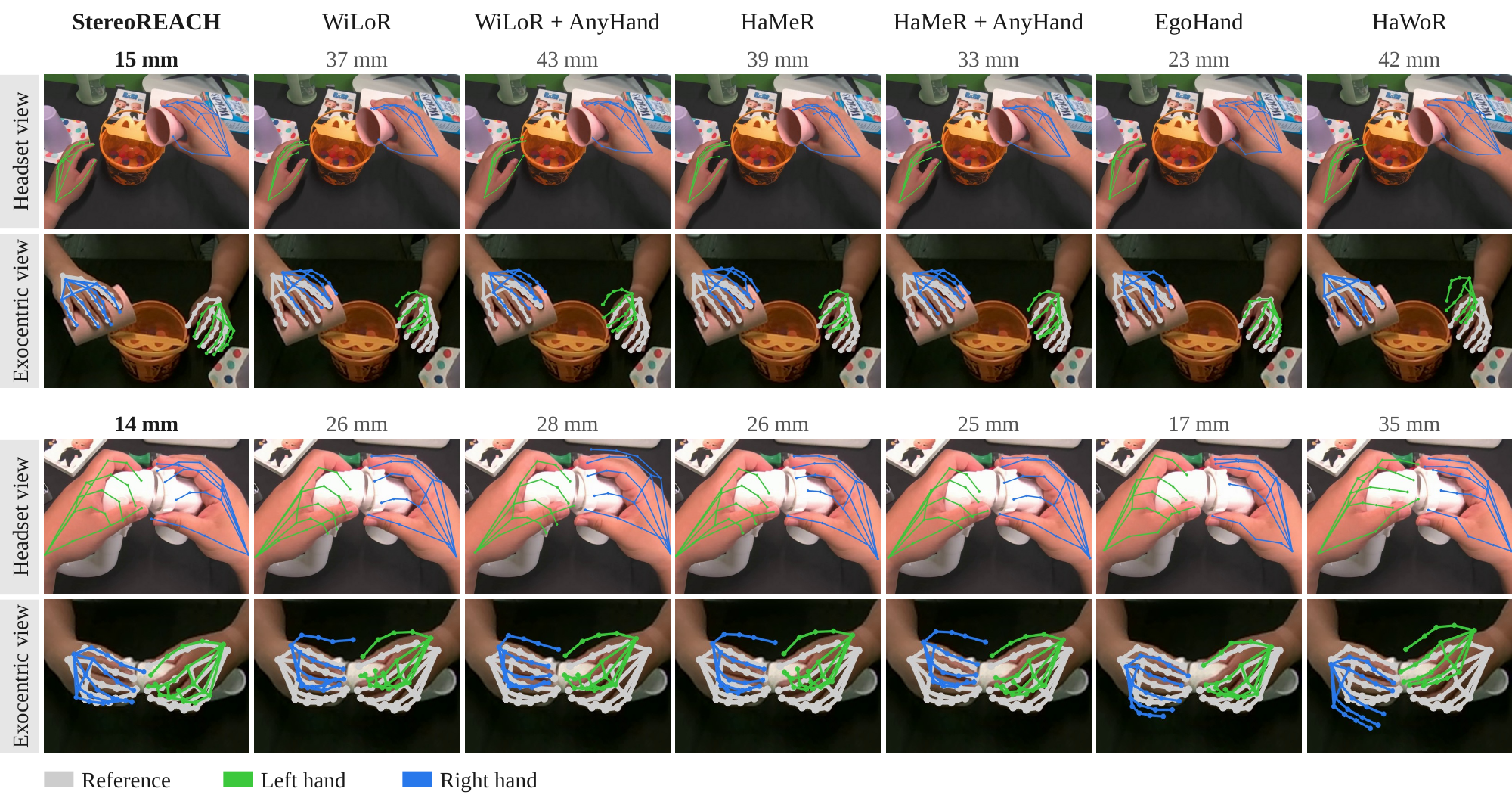}
\caption{\textbf{Hand estimates of the methods of \cref{tab:lab_hand} in the headset view and in an exocentric camera, at two instants.} Numbers are the camera-frame MPJPE in that frame.}
\label{fig:supp_depth_compare}
\end{figure*}

\paragraph{Results.}
\Cref{tab:supp_anyhand} reports means and medians for the methods and hands of \cref{tab:lab_hand}.
In the exocentric views of \cref{fig:supp_depth_compare}, the monocular estimates lie at the wrong depth along the headset's viewing rays.

\begin{table*}[!tp]
\centering
\footnotesize
\setlength{\tabcolsep}{6pt}
\caption{\textbf{Hand pose error against the laboratory reference, means and medians.}}
\label{tab:supp_anyhand}
\begin{tabular}{@{}lcccccc@{}}
\toprule
 & \multicolumn{3}{c}{Camera frame} & \multicolumn{3}{c}{Aligned hand} \\
\cmidrule(lr){2-4}\cmidrule(lr){5-7}
Method & MPJPE$\downarrow$ & PCK AUC$\uparrow$ & RTE$\downarrow$ & Root-rel.$\downarrow$ & PA-MPJPE$\downarrow$ & PA scale \\
(mean / med.) & (mm) & (0--50\,mm) & (mm) & (mm) & (mm) & (1 = true size) \\
\midrule
WiLoR~\cite{wilor} & 29.3/26.9 & 0.442 & 23.4/21.4 & 17.8/16.7 & 6.2/5.7 & 1.08/1.08 \\
\quad + AnyHand~\cite{anyhand} & 38.1/36.4 & 0.295 & 31.3/30.4 & 18.9/17.6 & 5.9/5.3 & 1.07/1.08 \\
HaMeR~\cite{hamer} & 29.9/27.4 & 0.436 & 22.8/20.9 & 19.8/18.3 & 6.5/5.9 & 1.08/1.08 \\
\quad + AnyHand~\cite{anyhand} & 27.6/25.3 & 0.468 & 21.4/19.8 & 17.0/15.8 & \textbf{5.3}/\textbf{4.9} & 1.07/1.08 \\
EgoHand~\cite{egohand} & 21.6/19.5 & 0.570 & 19.8/19.1 & 19.2/19.2 & 7.8/7.7 & 1.08/1.08 \\
HaWoR~\cite{hawor} & 42.3/41.6 & 0.274 & 43.3/46.0 & 17.0/17.5 & 6.4/6.1 & 1.07/1.08 \\
\midrule
\textbf{StereoREACH} & \textbf{15.7}/\textbf{14.6} & \textbf{0.687} & \textbf{14.7}/\textbf{13.7} & \textbf{16.8}/\textbf{15.7} & 6.7/6.5 & \textbf{0.98}/\textbf{0.98} \\
\bottomrule
\end{tabular}
\end{table*}

As shown in \cref{tab:supp_shape}, shapes from the shape graph are closer to the reference than WiLoR's per-frame shapes, which stay close to the MANO mean shape. Their hand length varies by only 0.25\% between frames but is 5\% too short against the reference.

\begin{table}[!tbp]
\centering
\footnotesize
\setlength{\tabcolsep}{2.5pt}
\caption{\textbf{Recording-specific hand shape estimates against the reference.}}
\label{tab:supp_shape}
\begin{tabular}{@{}lccc@{}}
\toprule
Shape & Bone error (mm) & PA scale & Length bias (mm) \\
\midrule
MANO mean shape & 2.3 & 1.056 & $-$8.9 \\
WiLoR & 2.4 & 1.055 & $-$9.3 \\
\textbf{StereoREACH} & \textbf{1.4} & \textbf{0.969} & \textbf{+6.7} \\
\bottomrule
\end{tabular}
\end{table}

\newpage
We trace PA-MPJPE (mean) through the stages on the hands of \cref{tab:lab_hand} that every stage annotates.
The WiLoR observation in the left view reaches 6.19\,mm with its own per-frame shape, 6.74\,mm with our frozen per-hand shape and 6.48\,mm with the reference shape.
The two-view pose graph then reaches 6.88\,mm and the released world temporal graph 6.69\,mm.

\section{Dataset details}
\label{sec:supp_dataset}

\begin{figure*}[!tp]
\centering
\includegraphics[width=\textwidth]{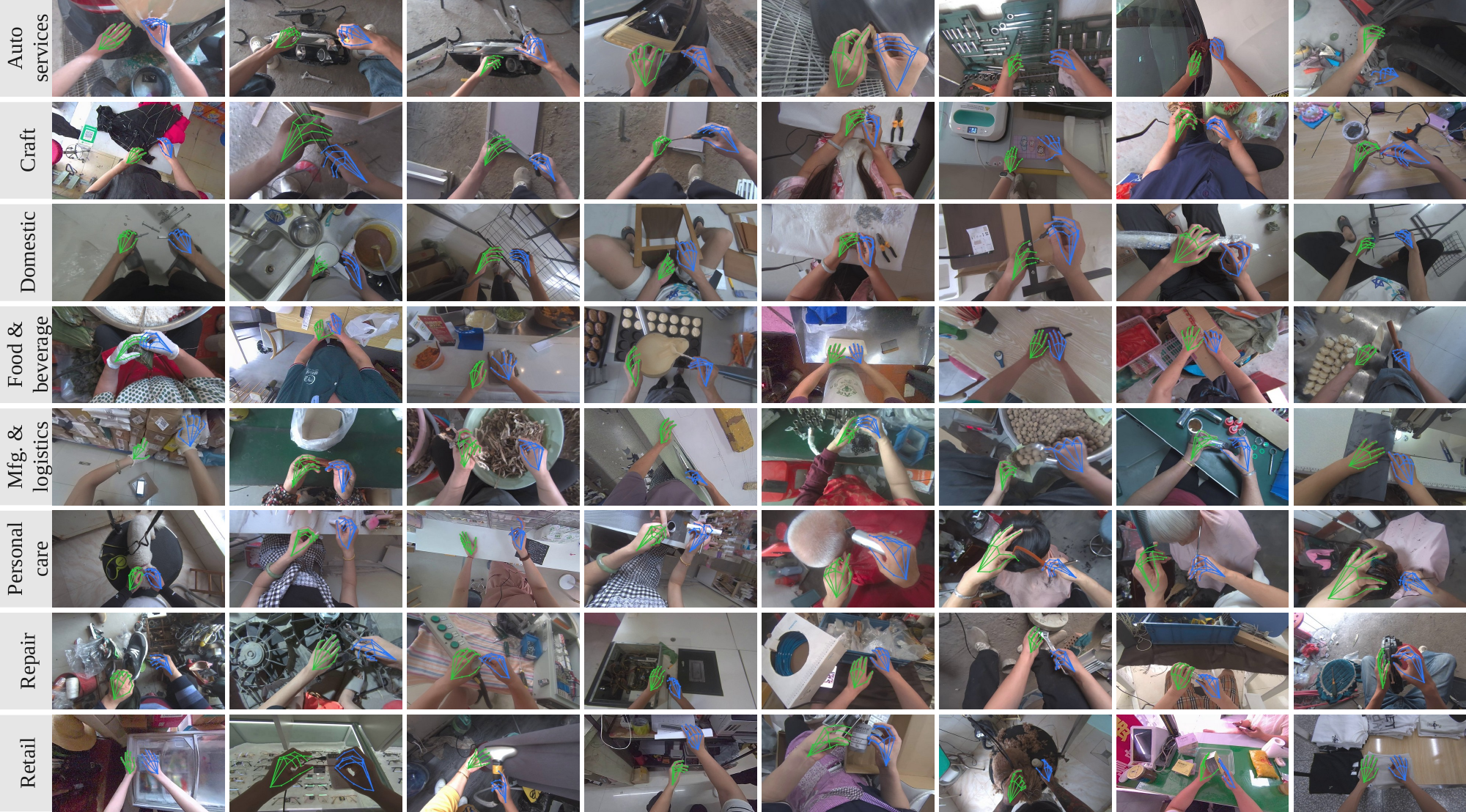}
\caption{\textbf{Workplace examples with annotated hands.} Rows group domains; left hands are green and right hands blue.}
\label{fig:supp_scene_grid}
\end{figure*}

\Cref{fig:supp_taxonomy} shows the released hours per workplace type and job, and \cref{fig:supp_scene_grid} shows hand annotations across the eight domains.

\paragraph{Hand-motion diversity.}
We compare the diversity of hand articulation and wrist trajectories in EgoREACH with other hand datasets.
We draw 7,701 training hands from each dataset.
Every hand is recomputed with the MANO mean shape and zero global orientation, mirrored to a right hand and represented by its 20 wrist-relative joints, so that articulation is compared independently of shape, viewpoint and global rotation.
A wrist trajectory is a 1\,s window of one wrist (16 poses at 15\,Hz) in the camera axes of its first frame, starting at the origin, with left wrists mirrored; we sample 7,701 windows per egocentric dataset with a moving camera (Aria sequences for HOT3D).
Following~\cite{caltennis}, we partition the pooled hands, and separately the pooled windows, into 1,000 $k$-means cells.

\paragraph{Metrics.}
Two hands are compared by their RMS joint distance.
The Cells column counts clusters containing at least three samples from a dataset; Ent.\ is normalized entropy.
Average pairwise distance (APD) is a diversity measure used in motion generation~\cite{dlow,diffh2o}.
Coverage is measured in both directions at 10\,mm RMS joint distance. \emph{Covered by EgoREACH} is the fraction of a dataset's hands with an EgoREACH neighbor, and \emph{Covering EgoREACH} is the reverse.

\paragraph{Results.}
As shown in \cref{tab:supp_coverage}, for every dataset except ARCTIC, EgoREACH covers a larger fraction of that dataset's hands than the dataset covers of EgoREACH.
Its wrist trajectories occupy 425 cells, behind HOT3D (664) and ARCTIC (583), whose wrists also move fastest (90th percentile 0.54 and 0.49\,m/s against 0.35\,m/s), and ahead of five other datasets.

\begin{table}[!tbp]
\centering
\footnotesize
\setlength{\tabcolsep}{4pt}
\caption{\textbf{Bidirectional hand articulation coverage within 10\,mm.}}
\label{tab:supp_coverage}
\begin{tabular}{@{}llrr@{}}
\toprule
Dataset & 3D labels & \makecell{Covered by\\EgoREACH} & \makecell{Covering\\EgoREACH} \\
\midrule
ARCTIC~\cite{arctic} & mocap & 52.0\% & 74.9\% \\
H2O~\cite{h2o} & fit & 94.6\% & 89.2\% \\
HOT3D~\cite{hot3d} & mocap & 90.9\% & 85.8\% \\
HOI4D~\cite{hoi4d} & fit & 70.7\% & 66.5\% \\
TACO~\cite{taco} & fit & 90.2\% & 86.6\% \\
DexYCB~\cite{dexycb} & fit & 92.7\% & 79.5\% \\
OakInk2~\cite{oakink2} & mocap & 93.5\% & 81.9\% \\
HO-3D~\cite{ho3d} & fit & 74.9\% & 65.4\% \\
H2O-3D~\cite{h2o3d} & fit & 90.0\% & 42.9\% \\
HO-Cap~\cite{hocap} & fit & 99.9\% & 68.1\% \\
\midrule
Mean & & 84.9\% & 74.1\% \\
\bottomrule
\end{tabular}
\end{table}
\begin{table}[!tbp]
\centering
\footnotesize
\renewcommand{\arraystretch}{1.12}
\setlength{\tabcolsep}{3pt}
\caption{\textbf{Diversity of hand articulation and wrist trajectories across datasets.} EgoDex~\cite{egodex} releases ARKit~\cite{arkit} joints rather than MANO parameters, so only its wrist trajectories are compared.}
\label{tab:diversity}
\begin{adjustbox}{max width=\linewidth}
\begin{tabular}{@{}ll|cc|ccc@{}}
\toprule
 & & \multicolumn{2}{c|}{Articulation} & \multicolumn{3}{c}{Wrist trajectory} \\
Dataset & View & Cells$\uparrow$ & Ent.$\uparrow$ & APD (cm)$\uparrow$ & Cells$\uparrow$ & Ent.$\uparrow$ \\
\midrule
\textbf{EgoREACH} & ego & 524 & 0.861 & 8.8 & 425 & 0.740 \\
\midrule
ARCTIC~\cite{arctic} & ego & \textbf{560} & \textbf{0.881} & \textbf{16.6} & 583 & \textbf{0.877} \\
HOT3D~\cite{hot3d} & ego & 411 & 0.826 & 15.9 & \textbf{664} & 0.864 \\
H2O~\cite{h2o} & ego & 433 & 0.836 & 5.7 & 311 & 0.651 \\
HOI4D~\cite{hoi4d} & ego & 405 & 0.816 & 11.0 & 358 & 0.808 \\
TACO~\cite{taco} & ego & 389 & 0.798 & 9.2 & 389 & 0.807 \\
OakInk2~\cite{oakink2} & ego & 324 & 0.756 & 8.8 & 362 & 0.640 \\
EgoDex~\cite{egodex} & ego & -- & -- & 7.0 & 345 & 0.581 \\
DexYCB~\cite{dexycb} & exo & 380 & 0.822 & -- & -- & -- \\
HO-3D~\cite{ho3d} & exo & 274 & 0.731 & -- & -- & -- \\
H2O-3D~\cite{h2o3d} & exo & 207 & 0.709 & -- & -- & -- \\
HO-Cap~\cite{hocap} & exo & 172 & 0.678 & -- & -- & -- \\
\bottomrule
\end{tabular}
\end{adjustbox}
\end{table}

\subsection{Job-specific motion patterns}
\label{sec:supp_occupation_motion}

\begin{figure*}[!tp]
\centering
\includegraphics[width=\textwidth]{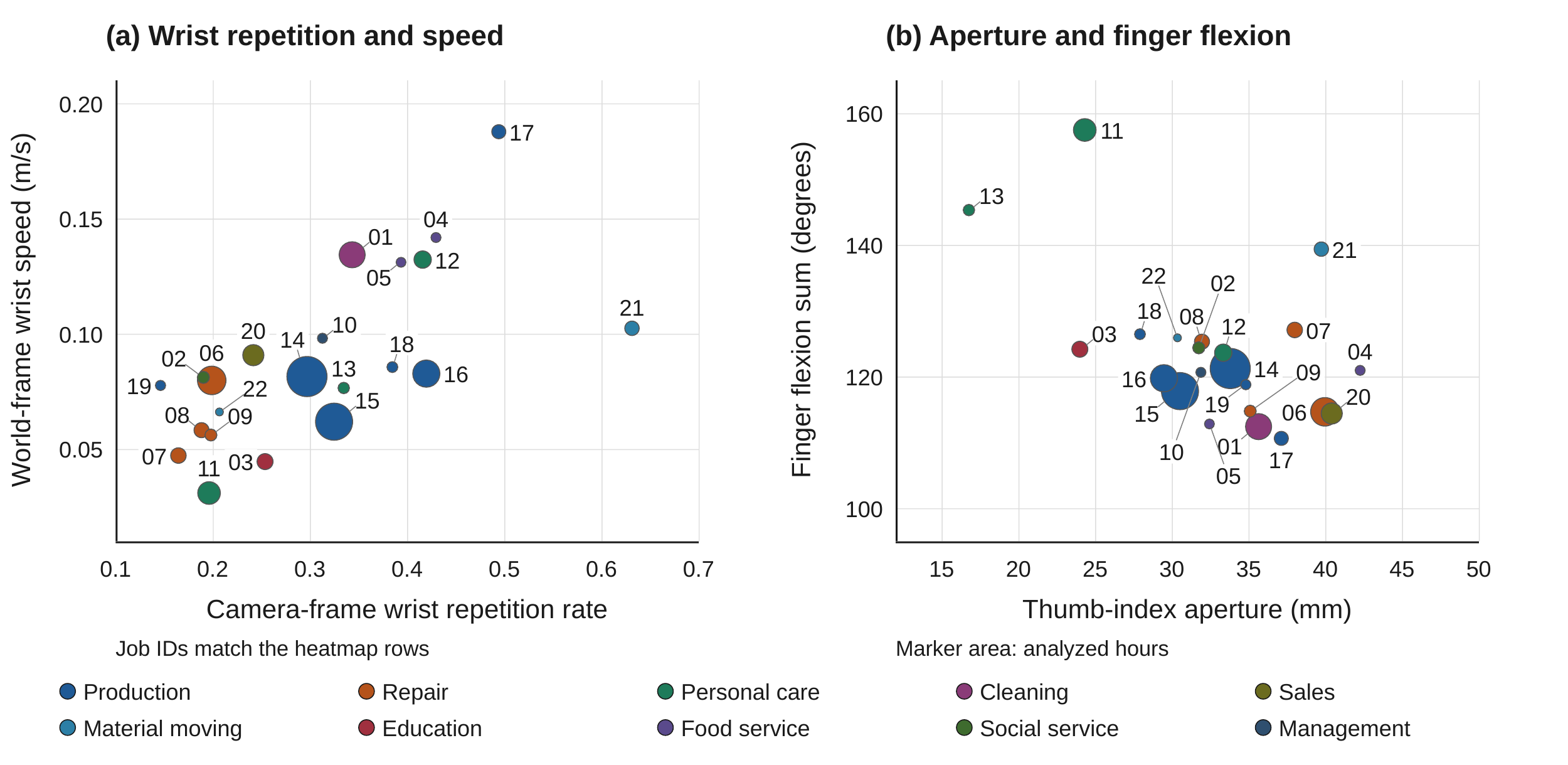}
\caption{\textbf{Job-specific motion patterns.} Marker area represents analyzed hours; IDs match \cref{fig:occupation_heatmap}.}
\label{fig:occupation_motion}
\end{figure*}

\begin{figure*}[!tp]
\centering
\includegraphics[width=\textwidth]{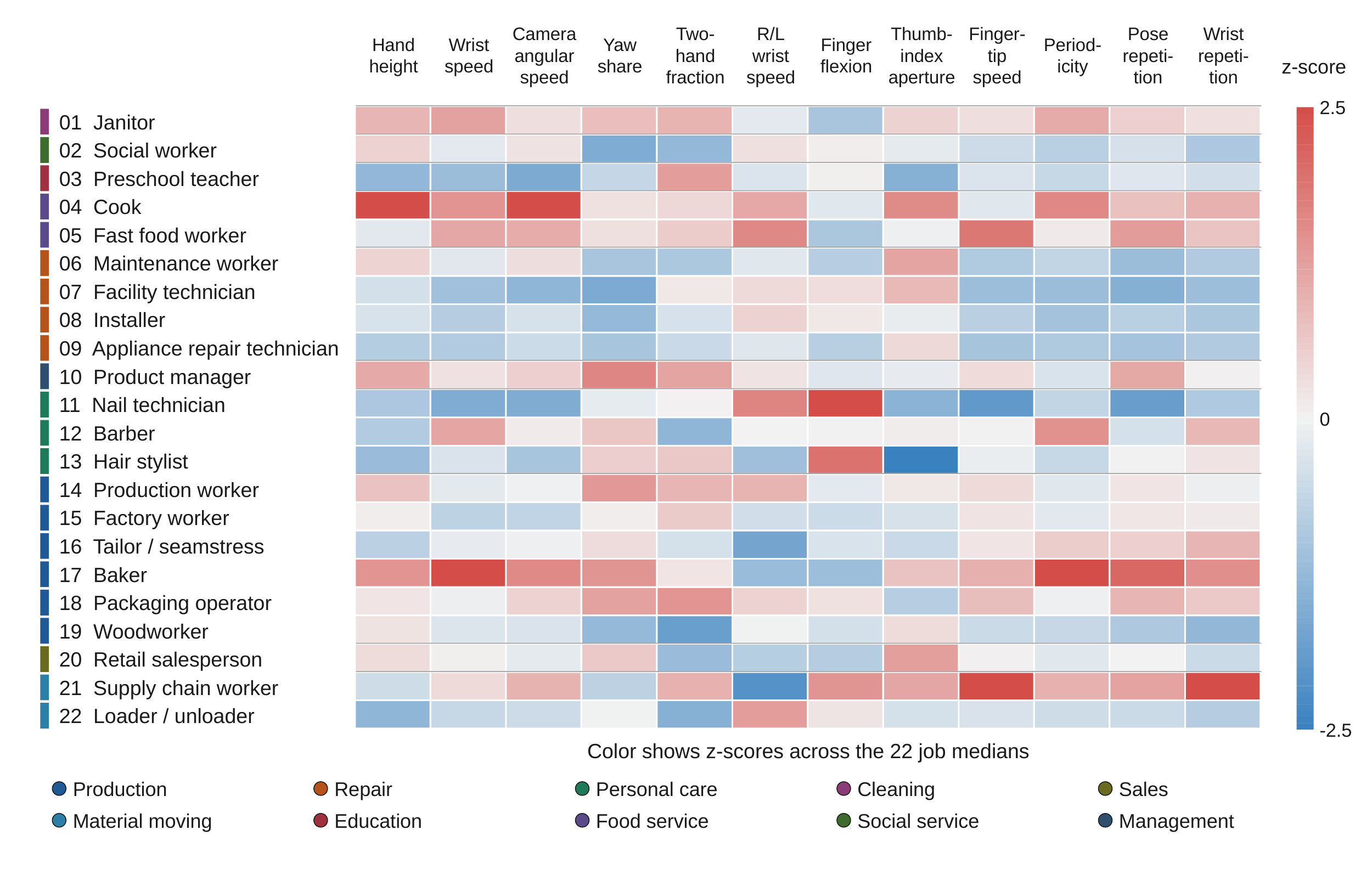}
\caption{\textbf{Job-level motion profiles.} Colors show feature-wise z-scores across job medians.}
\label{fig:occupation_heatmap}
\end{figure*}

\paragraph{Setup.}
We analyze the released episodes using 15\,Hz camera poses, world-frame wrists, left-camera-frame 21 hand joints and hand-validity flags.
The job profiles cover 22 jobs with at least ten recordings (951 recordings, 358.5\,h).
Within each recording, we average episode summaries, weighting frame-based features by frame counts and repetition features by the number of usable segments.
Profiles are medians across recordings (\cref{fig:occupation_motion,fig:occupation_heatmap,tab:occupation_profiles}).

We train a random forest on the 20 features in \cref{tab:occupation_effects}.
We evaluate it with collection sites held out, on 14 jobs with at least ten recordings and at least three collection sites (755 recordings, 38 collection sites, 280.0\,h).
Three-fold stratified group cross-validation, repeated over three random splits, keeps collection sites disjoint and all jobs in every training fold.

\paragraph{Metrics.}
\emph{Camera and wrists.}
Camera pitch is the elevation of the optical axis in the gravity-aligned frame, and the yaw share is the share of head rotation about the vertical axis, $\sum_t\theta_t|a_{t,z}|/\sum_t\theta_t$, where $\theta_t$ and $\mathbf a_t$ denote the angle and world-frame axis of the rotation between consecutive frames.
We record the median and 90th-percentile camera angular speed and wrist speed, the median camera translation speed, the hand height below the camera and the horizontal camera--wrist distance.
The two-hand fraction is the share of frames with any hand in which both hands are annotated, and on these frames we compute the log$_2$ ratio of the mean right and left wrist speeds and their Pearson correlation.

\emph{Finger motion.}
Flexion sums the three bone-direction angles from the wrist to the fingertip, averaged over the four non-thumb fingers, and aperture is the thumb-tip to index-tip distance.
Fingertip speed averages the speeds of the five fingertips after we mirror left hands and align each hand to a palm frame with a wrist-to-middle-MCP length of 95\,mm.

\emph{Repetition.}
We cut episodes into non-overlapping 20\,s segments and use the hand that is valid in at least 90\% of a segment (the faster one if both are).
Periodicity is the largest autocorrelation peak of the detrended camera-frame wrist position at lags of 0.67--8\,s, and we record its lag and the fraction of segments whose peak exceeds 0.5.
The repetition rate counts how often a reference pose recurs within a near threshold at least 2\,s after the hand has moved beyond an away threshold (10/25\,mm RMS for hand-local joints, 3/8\,cm for camera-frame wrists).

\emph{Classification and effect size.}
Classification is scored by balanced accuracy.
We report the effect size $E=(H-K+1)/(N-K)$, where $H$ is the Kruskal--Wallis statistic, $K$ the number of jobs and $N$ the number of finite observations.
We compute $E$ across recordings (22 jobs) and across job-by-site medians (70 pairs from the 14 jobs evaluated with collection sites held out).

\paragraph{Results.}
Over the three splits, the balanced accuracy is 26.8\%, 26.2\% and 26.2\% (mean 26.4\%), against 7.1\% for chance.
Hand height, wrist repetition, periodicity, aperture, yaw share and fingertip speed have the largest effect sizes across site medians (\cref{tab:occupation_effects}).
For example, cooks' wrist repetition rate is 0.430 versus 0.199 for maintenance workers; nail technicians combine low wrist speed (0.031\,m/s) with high summed finger flexion (157.5$^\circ$).

\section{Language annotation}
\label{sec:supp_language}

\paragraph{Pipeline.}
We use the final 3D hand poses of StereoREACH to mark the wearer's left and right hands in the rectified left video.
We burn a clock into the frames and process the video at 3\,fps in chunks of up to 600\,s.
The pipeline groups per-hand contact tags into hold episodes and uses them to propose and consolidate atomic actions (\cref{tab:lang_stages}).
Consolidation reads the start and end times from the clock and keeps concurrent actions of the two hands.

\begin{figure*}[!tp]
\centering
\includegraphics[width=\textwidth]{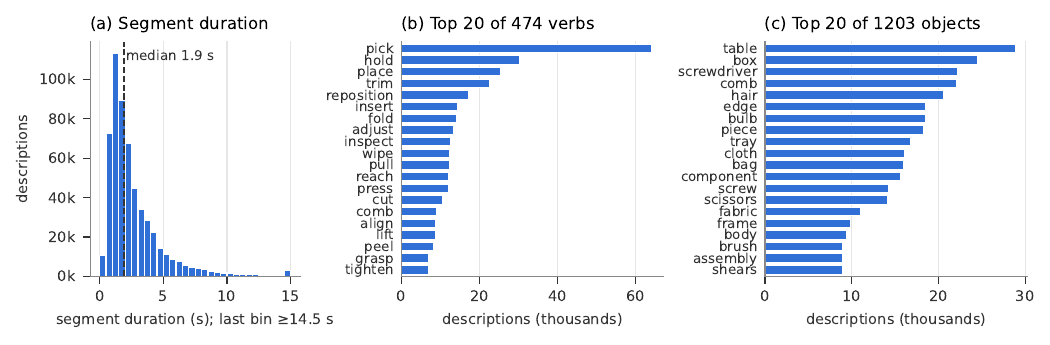}
\caption{\textbf{Atomic-action descriptions in the released episodes.} (a) Segment durations. (b, c) The most frequent verb and object lemmas among those that occur at least ten times.}
\label{fig:lang_stats}
\end{figure*}

\paragraph{Post-processing.}
We drop a segment that is mostly covered by another and trim slight overlaps, which leaves at most one description per frame.
Of the 757,943 consolidated segments, 84.8\% are unchanged, 10.5\% are trimmed and 4.7\% are removed.
We then align the segments to the released episodes and discard pieces shorter than 0.3\,s.
Human annotators review and correct every description against the video (\cref{sec:supp_qa}).
\Cref{fig:lang_stats} summarizes the released descriptions.
Of these, 14.4\% name the left hand, 16.6\% the right hand and 29.6\% both hands.

\section{Vision-language-action experiment}
\label{sec:supp_vla}
\paragraph{Initializations.}
All policies use the VITRA architecture~\cite{vitra}, which combines a PaliGemma-2 (3B) backbone~\cite{paligemma2} with a diffusion-transformer action head~\cite{dit} that predicts a chunk of 16 future actions.
The EgoREACH and EgoDex models start from the same PaliGemma-2 weights with a freshly initialized action head and follow the same pretraining recipe (\cref{tab:supp_vla_hparams}), so they differ in their pretraining data and its preparation.
The released VITRA-VLA-3B checkpoint, pretrained on about 1M episodes of human videos, serves as a reference.

\paragraph{Pretraining data.}
A training sample starts at an anchor frame where a hand is tracked and one atomic-action description covers the frame and the next 16 frames, so an action chunk never crosses the boundary of a description.
Frames that do not meet this condition are not used as anchors.
We selected the EgoREACH subset from the training recordings at random.
The selection targeted 60\,h of video, and the 125 selected recordings contain 56.8\,h of video and 3,601 episodes.
Of this video, 39.0\,h lie in released episodes and 30.5\,h qualify as anchor frames, which gives 3,291,777 anchor frames.
The EgoDex~\cite{egodex} subset is a seeded random sample of training episodes stratified over tasks, which covers 117 of the 118 task groups of the EgoDex training release in 33.2\,h with 3,291,811 anchor frames; many of these groups pair a task with its reverse.

\paragraph{Hand poses.}
EgoREACH provides MANO~\cite{mano} hands directly (\cref{sec:pipeline}).
EgoDex provides 25 ARKit~\cite{arkit} joints per hand, each with a position and orientation, and we fit MANO to the wrist pose and to the 21 joints that correspond to MANO joints.
The fit keeps the ARKit wrist pose up to one fixed rotation per hand side that aligns the two wrist frames, fits the MANO shape per episode to the ARKit bone lengths, and optimizes the finger joint angles per frame to match the ARKit bone directions with joint-angle limits, a twist prior and temporal smoothness.
Since EgoDex has no independent MANO ground truth, we measure how closely the fit follows the ARKit joints.
Over the 3,215 episodes of the EgoDex test split, the median bone-direction error is 2.2 to 4.6$^\circ$ across the bone groups and the median joint distance is 9.8\,mm, which measures agreement with the source annotations.

\paragraph{Observations and actions in pretraining.}
The policy receives the egocentric image, a language instruction and the state of each hand.
The hand state consists of the wrist position and orientation (XYZ Euler angles) in the anchor camera frame, the 45 MANO finger joint angles and the MANO shape.
For each of the next 16 frames and each hand, the policy predicts the wrist translation increment $\mathbf t_{k+1}-\mathbf t_k$, the rotation increment $R_{k+1}R_k^\top$ and the 45 absolute finger joint angles.
Both increments are expressed in the anchor camera frame, and the rotation increment is given as XYZ Euler angles in radians.
Steps at which the hand is untracked in either frame are excluded from the loss.
Both models are pretrained for one epoch over their anchor frames, which takes 12,859 steps with batch 256.

\paragraph{Instructions.}
The released descriptions form one track per recording, and a description may name the left hand, the right hand or both (\cref{sec:supp_language}).
For pretraining, Gemini 3.8 Flash~\cite{gemini} assigns each description to the hand or hands that perform it, given the description, per-hand motion statistics and one frame with the tracked hands drawn; it splits compound descriptions and keeps their wording.
The instruction then joins the descriptions of the two hands into ``Left hand: \dots{} Right hand: \dots'', where a hand without an assigned action reads ``None''. Following VITRA, a hand that reads ``None'' is still supervised with its tracked motion.
EgoDex provides one description per episode without naming a hand, so we place it on the hands that move in the episode and let the other hand read ``None''. A hand counts as moving when it is tracked in at least half of the frames and its wrist moves at least 1 mm per frame on average; when neither hand qualifies, the faster hand receives the description.

\paragraph{Robot fine-tuning.}
Each model is fine-tuned on the same 100 DexJoCo~\cite{dexjoco} demonstrations per task (\cref{tab:supp_tasks}), which were collected by teleoperation in simulation with Franka arms and 16-DoF Allegro hands.
For each arm, the robot state contains the wrist (flange) position, its orientation as a quaternion and the 16 Allegro finger-joint positions (23 dimensions).
The action contains the target wrist position and the target wrist orientation as an axis-angle vector, both absolute in the world frame, and 16 absolute finger-joint targets (22 dimensions).
The robot hand and its action space differ from the human hand seen in pretraining, so we re-initialize the input, state and output projections of the action head and keep the rest of the model, which carries the pretrained backbone and action-head trunk over to the robot.
We train all parameters except the vision encoder for 2,000 steps with batch 256 (\cref{tab:supp_vla_hparams}).

\paragraph{Evaluation.}
The DexJoCo evaluator runs the policy asynchronously in real time.
While the policy computes a chunk, the robot continues the previous chunk or holds its pose, and when the chunk arrives, the actions that correspond to the elapsed control steps are discarded.
Results therefore depend on the inference speed of the machine.
Our evaluator keeps this execution logic and replaces the measured delay with a fixed delay of $L$ control steps per episode.
It pauses the simulation while the policy computes a chunk from the current observation, runs $L$ steps as the real-time evaluator does during inference, and then passes the chunk to the unchanged DexJoCo code that receives and executes it; the next chunk is requested every $L+1$ steps.
This separates the results from the hardware and lets us evaluate many episodes in parallel.
We draw $L$ once per episode from the per-episode median delays that the real-time evaluator produced on an NVIDIA L40S GPU over 9,823 episodes (5 steps in 91.3\%, 4 steps in 8.2\% and 3, 6 or 7 steps in the remaining 0.5\%).
\emph{Standard} uses 100 episodes per task, from two evaluation seeds with 50 initial states each, and \emph{Distractors} uses the same initial states with three distractor placements each, giving 300 episodes per task.
All models use this evaluator with the same initial states, delays and diffusion noise seed for the $k$-th action request of each episode.
Repeated evaluations of a checkpoint on our H100 machines gave identical episode outcomes.

\begin{figure*}[!tp]
\centering
\includegraphics[width=0.85\textwidth]{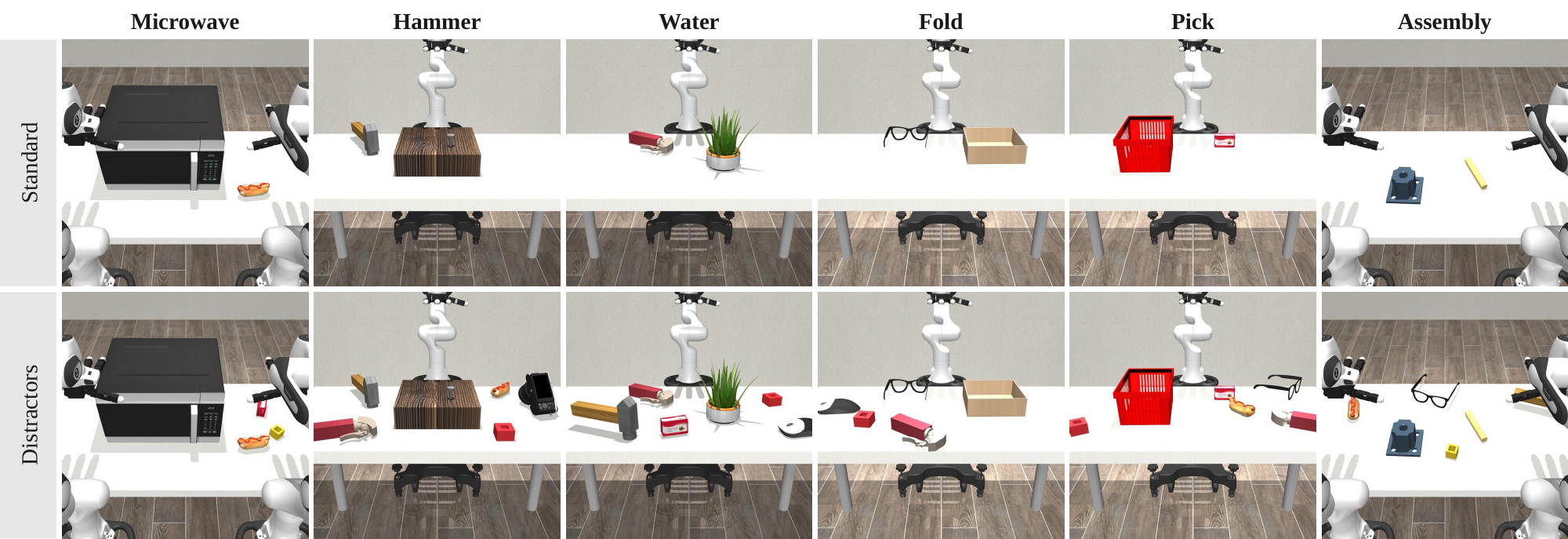}
\caption{\textbf{Standard and Distractors scenes.} Main camera of the policy at the first initial state of each task, without distractors (top) and with the distractors of the first layout (bottom). The robot and the task objects start in the same state in both rows, and the number of placed distractors depends on the free space on the table (\cref{tab:supp_distractor_count}).}
\label{fig:supp_distractors}
\end{figure*}

\paragraph{Distractors.}
The \emph{Distractors} condition keeps the initial states of \emph{Standard} and adds four movable objects from other DexJoCo tasks (\cref{fig:supp_distractors}).
Each object is placed at a random free position within the central 70\% of the table and at least 3\,cm from the robot, the task objects and the other distractors.
An object that finds no free position is left out, so tasks with larger fixtures receive fewer objects (\cref{tab:supp_distractor_count}).
Each initial state receives three placements from three placement seeds, giving 300 distractor scenes per task, and all models are evaluated on the same scenes.
Almost all placed distractors are visible in the main camera of the policy.

\paragraph{Pick with distractors.}
With distractors, pick success drops to near zero for all pretrained models (\cref{tab:supp_vla}).
To find whether the drop comes from the images the policy receives or from physical contact with the distractors, we evaluated the first layout in two variants with 100 episodes each.
With the distractors visible and without collision shapes, success is 0\% for all three pretrained models.
With the distractors hidden from the camera and keeping their collision shapes, success is 62 to 68\%, close to the 63 to 66\% without distractors.
The drop thus comes from seeing the distractors, and it affects the three pretraining sources alike.
In failed episodes, the robot hand grasps the boxed food, turns toward the distractors and releases it.

\paragraph{Effect of human-video pretraining.}
\Cref{tab:supp_vla} adds a model fine-tuned from PaliGemma-2 without human-video pretraining, with the same recipe, seed and evaluator as \cref{tab:vla}.
Under \emph{Standard}, human-video pretraining improves every task and raises the mean success rate from 39.0\% to between 58.7\% and 62.8\%.
With distractors, the gains concentrate on hammer and water, where all three pretrained models improve by 15 to 47 points and EgoREACH improves the most.
Pick and assembly stay below 10\% for all models with distractors.

\raggedbottom
\section{Hand-pose experiment details}
\label{sec:supp_bench}

\paragraph{Setup.}
We split EgoREACH by recording into 1,195 training, 24 validation and 24 test recordings.
We sample training crops at 2\,fps, cycling through the training recordings, and express the final StereoREACH hand poses in the virtual camera of each crop.

We evaluate every frame at 30\,fps and give all models ground-truth boxes and handedness with HaMeR's crop geometry.
We use all egocentric H2O sequences, the egocentric view of the ARCTIC validation subject (its test labels are withheld) and the Aria sequences of the two held-out HOT3D participants.
For HOT3D, each hand is seen through a hand-centered virtual pinhole camera, in both training and testing.
The EgoREACH test set uses our annotations of the 24 test recordings as reference.
On the exocentric benchmarks, we follow the official FreiHAND and HO-3D v2 protocols and use all HO-Cap benchmark images.

\paragraph{Metrics.}
Root-rel.\ is the wrist-relative MPJPE, PA-MPJPE is Procrustes-aligned and RTE is root translation error (all in mm); 2D EPE is keypoint error in pixels, and acceleration error is in mm/frame$^2$.
On the exocentric benchmarks, PA-MPVPE is the Procrustes-aligned vertex error in mm; F@5 and F@15 are F-scores at 5 and 15\,mm.

\paragraph{Results.}
Tables~\ref{tab:supp_crossdata_full}--\ref{tab:supp_std_full} report the full results.
With HaMeR, adding EgoREACH lowers PA-MPJPE on HOT3D and ARCTIC, whereas adding HOT3D or ARCTIC raises it on the EgoREACH test set (6.43 and 6.83 versus 6.07\,mm for the baseline; \cref{tab:supp_crossdata_full}).
Adding EgoREACH also lowers the acceleration error relative to the original-data baseline, for HaMeR on all three test sets and for WiLoR on H2O (\cref{tab:supp_ego_full}).
On ARCTIC, HaMeR's EgoREACH fine-tune places the wrists farther from the camera than the baseline (median signed wrist depth error $+$66 versus $+$29\,mm), which raises RTE while root-relative MPJPE, PA-MPJPE, 2D EPE and acceleration error fall.
On the exocentric benchmarks, the EgoREACH fine-tunes stay within 0.07\,mm PA-MPJPE of the original-data baselines on FreiHAND and HO-3D v2, and lower it on HO-Cap by 0.16\,mm for HaMeR and 0.12\,mm for WiLoR.

\section{Dataset access and annotation methods}
\label{sec:supp_dataset_comparison}
\renewcommand{\floatpagefraction}{0.7}\renewcommand{\dblfloatpagefraction}{0.95}%
\makeatletter\setlength{\@fptop}{0pt}\setlength{\@fpsep}{14pt}\makeatother
\begin{table*}[!tp]
\centering
\footnotesize
\setlength{\tabcolsep}{5pt}
\caption{\textbf{Job profile sizes and selected motion summaries.}}
\label{tab:occupation_profiles}
\begin{tabular}{@{}rlrrr|rrrr@{}}
\toprule
ID & Job & Rec. & Sites & Hours & Wrist repetition & Wrist speed (m/s) & Aperture (mm) & Flexion ($^\circ$) \\
\midrule
01 & Janitor & 65 & 1 & 28.2 & 0.343 & 0.134 & 35.6 & 112.4 \\
02 & Social worker & 17 & 1 & 6.2 & 0.190 & 0.081 & 31.8 & 124.4 \\
03 & Preschool teacher & 23 & 1 & 10.7 & 0.254 & 0.045 & 24.0 & 124.2 \\
04 & Cook & 21 & 6 & 4.2 & 0.430 & 0.142 & 42.3 & 121.0 \\
05 & Fast food worker & 15 & 1 & 4.0 & 0.394 & 0.131 & 32.4 & 112.8 \\
06 & Maintenance worker & 108 & 9 & 33.8 & 0.199 & 0.080 & 40.0 & 114.7 \\
07 & Facility technician & 21 & 2 & 10.0 & 0.165 & 0.047 & 38.0 & 127.1 \\
08 & Installer & 28 & 3 & 9.4 & 0.188 & 0.058 & 32.0 & 125.3 \\
09 & Appliance repair technician & 15 & 3 & 6.0 & 0.198 & 0.056 & 35.1 & 114.8 \\
10 & Product manager & 13 & 3 & 4.2 & 0.313 & 0.098 & 31.9 & 120.7 \\
11 & Nail technician & 42 & 3 & 21.4 & 0.196 & 0.031 & 24.3 & 157.5 \\
12 & Barber & 43 & 4 & 12.6 & 0.416 & 0.132 & 33.3 & 123.6 \\
13 & Hair stylist & 11 & 3 & 5.4 & 0.335 & 0.077 & 16.8 & 145.3 \\
14 & Production worker & 163 & 7 & 67.0 & 0.297 & 0.081 & 33.8 & 121.2 \\
15 & Factory worker & 157 & 9 & 57.3 & 0.325 & 0.062 & 30.5 & 117.8 \\
16 & Tailor / seamstress & 73 & 6 & 30.8 & 0.420 & 0.083 & 29.5 & 119.8 \\
17 & Baker & 26 & 1 & 8.2 & 0.494 & 0.188 & 37.1 & 110.6 \\
18 & Packaging operator & 12 & 3 & 4.9 & 0.385 & 0.086 & 27.9 & 126.5 \\
19 & Woodworker & 16 & 3 & 4.3 & 0.146 & 0.078 & 34.8 & 118.8 \\
20 & Retail salesperson & 53 & 8 & 18.6 & 0.242 & 0.091 & 40.4 & 114.4 \\
21 & Supply chain worker & 18 & 2 & 8.7 & 0.631 & 0.102 & 39.7 & 139.4 \\
22 & Loader / unloader & 11 & 2 & 2.6 & 0.207 & 0.066 & 30.4 & 125.9 \\
\bottomrule
\end{tabular}

\end{table*}
\begin{table*}[!tp]
\centering
\footnotesize
\setlength{\tabcolsep}{3pt}
\caption{\textbf{Job-related variation in motion features.}}
\label{tab:occupation_effects}
\begin{adjustbox}{max width=\textwidth}
\begin{tabular}{@{}lrr|lrr@{}}
\toprule
Feature & Recording $E$ & Site-median $E$ & Feature & Recording $E$ & Site-median $E$ \\
\midrule
Camera pitch & 0.161 & 0.041 & Right/left speed ratio (log$_2$) & 0.180 & 0.072 \\
Camera angular speed (median) & 0.219 & 0.177 & Wrist-speed correlation & 0.052 & 0.092 \\
Camera angular speed (p90) & 0.188 & 0.157 & Finger flexion sum & 0.230 & 0.200 \\
Yaw share & 0.402 & 0.273 & Thumb-index aperture & 0.208 & 0.290 \\
Camera translation speed & 0.255 & 0.195 & Fingertip speed & 0.283 & 0.241 \\
Hand height below camera & 0.317 & 0.475 & Periodicity & 0.268 & 0.330 \\
Horizontal wrist distance & 0.219 & 0.106 & High-periodicity fraction & 0.100 & 0.226 \\
Wrist speed (median) & 0.320 & 0.179 & Autocorrelation peak lag & 0.053 & 0.041 \\
Wrist speed (p90) & 0.279 & 0.194 & Pose repetition rate & 0.309 & 0.228 \\
Two-hand fraction & 0.231 & 0.165 & Camera-frame wrist repetition rate & 0.398 & 0.431 \\
\bottomrule
\end{tabular}

\end{adjustbox}
\end{table*}
\begin{table*}[!tp]
\centering
\footnotesize
\setlength{\tabcolsep}{6pt}
\caption{\textbf{Language annotation stages.}}
\label{tab:lang_stages}
\begin{tabular}{@{}lllll@{}}
\toprule
Stage & Model & Input & Window & Output \\
\midrule
Contact tagging & Gemini 3.1 Flash-Lite & hand crops at 3\,fps & 6\,s, stride 4\,s & contact and object per second and hand \\
Hold grouping & Gemini 3.8 Flash & chunk at 3\,fps, contact tags & whole chunk & hold episodes, canonical names \\
Proposal & Gemini 3.8 Flash & chunk, hold episodes & 4 and 8\,s, stride half a window & candidate actions \\
Consolidation & Gemini 3.8 Flash & candidates, hold episodes & 16\,s & atomic descriptions \\

\bottomrule
\end{tabular}
\end{table*}
\begin{table*}[!tp]
\centering
\footnotesize
\setlength{\tabcolsep}{4.5pt}
\caption{\textbf{Cross-dataset transfer: HaMeR fine-tuned with the same number of hands from EgoREACH, HOT3D or ARCTIC (\cref{tab:handpose_crossdata}).} PA-MPJPE in mm; dashes omit seen datasets, and bold marks the best result on an unseen dataset.}
\label{tab:supp_crossdata_full}
\begin{tabular}{@{}l|c|ccc@{}}
\toprule
Training data (+ original data) & EgoREACH & HOT3D & ARCTIC & H2O \\
\midrule
Baseline (original data only) & \textbf{6.07} & 8.39 & 9.74 & 6.56 \\
EgoREACH & -- & \textbf{7.63} & 9.46 & 6.57 \\
HOT3D & 6.43 & -- & \textbf{9.07} & \textbf{6.54} \\
ARCTIC & 6.83 & 8.45 & -- & 6.82 \\
\bottomrule
\end{tabular}
\end{table*}
\begin{table*}[!tp]
\centering
\footnotesize
\setlength{\tabcolsep}{4pt}
\caption{\textbf{Hand pose estimation with and without EgoREACH, all metrics (\cref{tab:handpose_std}).} Entries are mean (90th percentile). Bold marks the best mean of each model. WiLoR is shown on H2O only, because its training data include HOT3D and ARCTIC.}
\label{tab:supp_ego_full}
\newcommand*{\suppdashfill}{\kern0pt\leaders\hbox to 3pt{\hss\vrule height 5.2pt depth -4.8pt width 1.5pt\hss}\hskip 0pt plus 1filll\kern0pt}%
\newcommand*{\suppdashrow}{\multicolumn{1}{@{}l|}{\suppdashfill} & \multicolumn{5}{l@{}}{\suppdashfill}\\[-6.5pt]}
\begin{adjustbox}{max width=\linewidth}
\begin{tabular}{@{}l|ccccc@{}}
\toprule
Model & Root-rel. & PA-MPJPE & RTE & 2D EPE (px) & Accel \\
\midrule
\multicolumn{6}{@{}l}{\textit{HOT3D}} \\
HaMeR~\cite{hamer} released & 20.41 (30.4) & 8.86 (13.1) & \textbf{71.32} (107.6) & \textbf{14.46} (20.1) & 8.77 (13.1) \\
HaMeR, original data (baseline) & \textbf{20.27} (30.9) & 8.39 (12.4) & 81.72 (131.8) & 15.00 (21.2) & 8.97 (13.6) \\
HaMeR w/ EgoREACH & 20.91 (31.4) & \textbf{7.63} (11.3) & 74.34 (102.0) & 15.15 (21.0) & \textbf{8.36} (12.2) \\
\midrule
\multicolumn{6}{@{}l}{\textit{ARCTIC}} \\
HaMeR released & 27.68 (42.0) & 10.02 (15.7) & \textbf{65.94} (115.9) & 61.20 (89.7) & 8.19 (13.4) \\
HaMeR, original data (baseline) & 27.38 (41.0) & 9.74 (14.9) & 69.31 (121.3) & 60.74 (92.7) & 8.37 (13.7) \\
HaMeR w/ EgoREACH & \textbf{25.29} (39.4) & \textbf{9.46} (15.0) & 104.11 (169.3) & \textbf{57.23} (93.3) & \textbf{6.89} (10.8) \\
\midrule
\multicolumn{6}{@{}l}{\textit{H2O}} \\
HaMeR released & 20.18 (32.2) & 7.06 (10.3) & 37.97 (79.3) & 13.02 (19.7) & 4.02 (7.4) \\
HaMeR, original data (baseline) & 20.09 (32.2) & \textbf{6.56} (9.6) & 36.95 (75.7) & 14.21 (21.1) & 4.18 (7.6) \\
HaMeR w/ EgoREACH & \textbf{18.67} (29.4) & 6.57 (9.4) & \textbf{27.34} (57.8) & \textbf{12.52} (18.4) & \textbf{3.51} (6.4) \\
\suppdashrow
WiLoR~\cite{wilor} released & 18.19 (28.4) & \textbf{6.10} (8.9) & 31.41 (65.3) & \textbf{11.21} (17.0) & 3.84 (7.0) \\
WiLoR, original data (baseline) & 18.83 (29.4) & 6.26 (9.2) & 32.15 (68.0) & 11.70 (17.6) & 3.95 (7.2) \\
WiLoR w/ EgoREACH & \textbf{18.04} (28.2) & 6.28 (9.1) & \textbf{26.96} (56.9) & 11.57 (17.4) & \textbf{3.42} (6.3) \\
\bottomrule
\end{tabular}
\end{adjustbox}
\end{table*}
\begin{table*}[!tp]
\centering
\footnotesize
\setlength{\tabcolsep}{2.2pt}
\caption{\textbf{Exocentric benchmarks after egocentric fine-tuning.} Each w/ EgoREACH row is compared with its original-data baseline; bold marks the better of the two.}
\label{tab:supp_std_full}
\begin{adjustbox}{max width=\linewidth}
\begin{tabular}{@{}l|cccc|cccc|cccc@{}}
\toprule
 & \multicolumn{4}{c|}{FreiHAND \cite{freihand}} & \multicolumn{4}{c|}{HO-3D v2 \cite{ho3d}} & \multicolumn{4}{c}{HO-Cap \cite{hocap}} \\
Method & PA-MPJPE$\downarrow$ & PA-MPVPE$\downarrow$ & F@5$\uparrow$ & F@15$\uparrow$ & PA-MPJPE$\downarrow$ & PA-MPVPE$\downarrow$ & F@5$\uparrow$ & F@15$\uparrow$ & PA-MPJPE$\downarrow$ & PA-MPVPE$\downarrow$ & F@5$\uparrow$ & F@15$\uparrow$ \\
\midrule
HaMeR~\cite{hamer} released & 6.11 & 5.78 & 0.780 & 0.990 & 7.72 & 7.93 & 0.635 & 0.980 & 6.23 & 5.96 & 0.745 & 0.987 \\
HaMeR, original data (baseline) & 6.19 & 5.86 & 0.775 & \textbf{0.990} & \textbf{7.78} & \textbf{7.98} & \textbf{0.630} & \textbf{0.980} & 6.30 & 6.03 & 0.740 & \textbf{0.987} \\
HaMeR w/ EgoREACH & \textbf{6.12} & \textbf{5.79} & \textbf{0.776} & \textbf{0.990} & 7.83 & 8.04 & 0.625 & \textbf{0.980} & \textbf{6.14} & \textbf{5.88} & \textbf{0.756} & 0.986 \\
\midrule
WiLoR~\cite{wilor} released & 5.61 & 5.18 & 0.820 & 0.992 & 7.55 & 7.78 & 0.641 & 0.982 & 6.22 & 5.94 & 0.747 & 0.987 \\
WiLoR, original data (baseline) & \textbf{5.72} & \textbf{5.31} & \textbf{0.810} & 0.991 & \textbf{7.58} & \textbf{7.80} & \textbf{0.640} & \textbf{0.982} & 6.12 & 5.83 & 0.756 & \textbf{0.988} \\
WiLoR w/ EgoREACH & 5.75 & 5.36 & 0.806 & \textbf{0.992} & 7.63 & 7.84 & 0.639 & \textbf{0.982} & \textbf{6.00} & \textbf{5.72} & \textbf{0.763} & \textbf{0.988} \\
\bottomrule
\end{tabular}
\end{adjustbox}
\end{table*}

\begin{table*}[!tp]
\centering
\footnotesize
\setlength{\tabcolsep}{5pt}
\caption{\textbf{DexJoCo tasks.} Each task provides 100 teleoperated demonstrations for fine-tuning, and success follows the DexJoCo criteria. The policy receives the main camera image, the robot state and the instruction below.}
\label{tab:supp_tasks}
\begin{tabular}{@{}lllp{0.58\textwidth}@{}}
\toprule
Task & Arms & Main camera & Instruction \\
\midrule
Microwave & two & egocentric & Open the microwave door, place the food inside the microwave, close the door, and press the start button. \\
Hammer & one & front & Use the hammer to drive the nail into the wooden board. \\
Water & one & front & Grasp the watering can and apply water to the plant. \\
Fold & one & front & Fold the glasses and place them into the case. \\
Pick & one & front & Place the boxed food into the bucket and then lift the bucket. \\
Assembly & two & egocentric & Grasp the tray with the left hand and the peg with the right hand, then insert the peg into the hole. \\
\bottomrule
\end{tabular}
\end{table*}

\begin{table*}[!tp]
\centering
\footnotesize
\setlength{\tabcolsep}{6pt}
\caption{\textbf{Training settings.} Both stages train all parameters except the frozen vision encoder with AdamW on 8 H100 GPUs. LM denotes the language model. Color augmentation varies brightness, contrast and saturation, as in VITRA.}
\label{tab:supp_vla_hparams}
\begin{tabular}{@{}lll@{}}
\toprule
 & Pretraining & Robot fine-tuning \\
\midrule
Steps / batch size & 12,859 (one epoch) / 256 & 2,000 / 256 \\
Learning rate & LM $10^{-5}$; action head $10^{-4}$ & $3\times10^{-5}$; re-initialized layers $3\times10^{-4}$ \\
Schedule & LM frozen for 750 steps; cosine tail to 10\% & 100 warmup steps; cosine decay to 10\% \\
Noise samples per example & 8 & 2 \\
State dropout & 0.1 & 0.1 \\
Image augmentation & perspective, field of view, rotation, color & color \\
Training time & 2.1 to 2.3\,h & about 20\,min per task \\
\bottomrule
\end{tabular}
\end{table*}

\begin{table*}[!tbp]
\centering
\footnotesize
\setlength{\tabcolsep}{4pt}
\caption{\textbf{Placed distractors.} Share of the 300 evaluated scenes per task with 2, 3 or 4 objects on the table, their mean number, and the share of placed objects visible in the main camera.}
\label{tab:supp_distractor_count}
\begin{tabular}{@{}lccccc@{}}
\toprule
Task & 2 & 3 & 4 & Mean & Visible \\
\midrule
Microwave & 77\% & 23\% & 0\%   & 2.23 & 100.0\% \\
Hammer    & 0\%  & 14\% & 86\%  & 3.86 & 99.5\% \\
Water     & 0\%  & 0\%  & 100\% & 4.00 & 99.7\% \\
Fold      & 16\% & 81\% & 3\%   & 2.87 & 100.0\% \\
Pick      & 0\%  & 39\% & 61\%  & 3.61 & 100.0\% \\
Assembly  & 0\%  & 10\% & 90\%  & 3.90 & 100.0\% \\
\bottomrule
\end{tabular}
\end{table*}

\begin{table*}[!tp]
\centering
\footnotesize
\setlength{\tabcolsep}{5pt}
\caption{\textbf{Success rate (\%) with and without human-video pretraining.} Same setup as \cref{tab:vla}. Distractor results average three layouts. None denotes fine-tuning from PaliGemma-2 without human-video pretraining. Bold marks the best model for each task within each condition.}
\label{tab:supp_vla}
\begin{tabular}{@{}lcccc|cccc@{}}
\toprule
 & \multicolumn{4}{c|}{Standard} & \multicolumn{4}{c}{Distractors} \\
\cmidrule(lr){2-5}\cmidrule(lr){6-9}
Task & None & VITRA & EgoDex & EgoREACH & None & VITRA & EgoDex & EgoREACH \\
\midrule
Microwave & 41.0 & 71.0 & \textbf{75.0} & 71.0 & 50.3 & 51.0 & 40.7 & \textbf{62.3} \\
Hammer    & 60.0 & 78.0 & \textbf{79.0} & 78.0 & 15.3 & 34.0 & 37.7 & \textbf{62.3} \\
Water     & 75.0 & 86.0 & 83.0 & \textbf{98.0} & 67.0 & 87.0 & 82.3 & \textbf{92.0} \\
Fold      & 11.0 & 48.0 & \textbf{58.0} & 56.0 & 9.0 & 2.3 & \textbf{19.7} & 10.0 \\
Pick      & 47.0 & \textbf{66.0} & 63.0 & 65.0 & \textbf{9.7} & 2.7 & 0.3 & 0.0 \\
Assembly  & 0.0 & 3.0 & 2.0 & \textbf{9.0} & 0.0 & 0.3 & 2.3 & \textbf{3.3} \\
\midrule
Mean      & 39.0 & 58.7 & 60.0 & \textbf{62.8} & 25.2 & 29.6 & 30.5 & \textbf{38.3} \\
\bottomrule
\end{tabular}
\end{table*}

\begin{table*}[!tp]
\centering
\scriptsize
\setlength{\tabcolsep}{4pt}
\caption{\textbf{Dataset access.} Only egocentric video hours are counted.}
\label{tab:supp_dataset_access}
\begin{adjustbox}{max width=\textwidth}
\begin{tabular}{@{}lrllll@{}}
\toprule
Dataset & Hours & Video type & Labels & IMU & Data access \\
\midrule
EPIC-KITCHENS-100~\cite{epickitchens100} & 100 & RGB mono & L & Subset & Public links \\
Ego4D~\cite{ego4d} & 3,670 & Mixed & L & Subset & Agreement \\
Ego-Exo4D~\cite{egoexo4d} & 221 & RGB mono & C H$^*$ L & Yes & Agreement \\
HOI4D~\cite{hoi4d} & 22 & RGB-D mono & D C H & Not listed & Published links \\
HOT3D~\cite{hot3d} & \makecell[r]{6.5 /\\7.4} & \makecell[l]{RGB mono /\\Grayscale stereo} & C H & Aria only & Sign-up \\
EgoMimic~\cite{egomimic} & 4 & RGB mono & P & \makecell[l]{Not in released\\HDF5 examples} & Public examples \\
EgoDex~\cite{egodex} & 829 & RGB mono & C H L & Not listed & Public files \\
Egocentric-10K~\cite{egocentric10k} & 10,000 & RGB mono & -- & Not listed & Sign-up \\
Open-AoE~\cite{openaoe} & 2,000 & RGB mono & C H L & Not listed & Public files \\
\makecell[l]{EgoVerse~\cite{egoverse}\\(paper aggregate)} & 1,362 & Mixed & D$^*$ C H L & Export-dependent & Public cloud route \\
EgoVerse-A~\cite{egoverse} & 75 & RGB mono & C H L & NR & Public cloud route \\
\makecell[l]{EgoVerse~\cite{egoverse}\\(RGB stereo)} & 933.5 & RGB stereo & D C H L & NR & Public cloud route \\
Xperience-10M~\cite{xperience10m} & NR & RGB stereo & D C H L & Reported & Manual approval \\
EgoViz-120~\cite{egoviz120} & 120.4 & RGB stereo & D C H L & Yes & Public data bucket \\
EgoLive~\cite{egolive} & 1,680 & RGB stereo & D C H L & Reported & Portal \\
EgoX-Data-6M~\cite{egoxperience} & 50 & RGB stereo & D C H L & NR & Planned \\
\midrule
\rowcolor{gray!10}
\textbf{EgoREACH} (ours) & \textbf{433} & \textbf{RGB stereo} & \textbf{D C H L} & \textbf{Yes} & Public files \\
\midrule
MEgoVista~\cite{megovista} & N/A & N/A & C H & Recorded & No dataset release found \\
\bottomrule
\end{tabular}
\end{adjustbox}
\par\smallskip
\begin{minipage}{\textwidth}
\footnotesize
D: dense depth; C: camera trajectory; H: finger-joint hand poses; P: palms only; L: language; $^*$subset.
Reported: IMU stated by the source.
NR: not reported or established; N/A: not applicable. The final MEgoVista row compares a method rather than a released dataset.

\end{minipage}
\end{table*}
\begin{table*}[!tp]
\centering
\scriptsize
\setlength{\tabcolsep}{4pt}
\renewcommand{\arraystretch}{1.0}
\caption{\textbf{Reported hand-pose and head-pose annotation methods.}}
\label{tab:supp_dataset_methods}
\begin{tabular}{@{}>{\raggedright\arraybackslash}p{.18\textwidth}>{\raggedright\arraybackslash}p{.17\textwidth}>{\raggedright\arraybackslash}p{.29\textwidth}>{\raggedright\arraybackslash}p{.30\textwidth}@{}}
\toprule
Dataset & Activity coverage & Hand-pose method & Head-pose / camera method \\
\midrule
EPIC-KITCHENS-100~\cite{epickitchens100} & Kitchen routines & Not provided & Not provided \\
Ego4D~\cite{ego4d} & Daily/work activities & Not provided & Not provided \\
Ego-Exo4D~\cite{egoexo4d} & Cooking, bike repair, sports, etc. & Automatic and manually corrected multi-view keypoints; triangulation & Aria MPS visual--inertial localization and SLAM \\
HOI4D~\cite{hoi4d} & Object interaction & Annotated RGB-D keypoints and measured shape; MANO fitting and manual correction & RGB-D SLAM after masking moving regions \\
HOT3D~\cite{hot3d} & Object interaction & Optical-marker tracking and hand-model fitting & Aria: MPS aligned to OptiTrack; Quest 3: optical mocap of the headset \\
EgoMimic~\cite{egomimic} & Tabletop manipulation & Aria MPS wrist/palm tracking & Aria MPS used in preprocessing; separate camera trajectories are not exported in the public HDF5 examples \\
EgoDex~\cite{egodex} & Tabletop manipulation & Vision Pro / ARKit device tracking; joint positions and orientations & Vision Pro / ARKit device tracking \\
Egocentric-10K~\cite{egocentric10k} & Factory work & Not provided & Not provided \\
Open-AoE~\cite{openaoe} & Daily/work activities & HaWoR~\cite{hawor}, SLAM alignment and joint refinement & DROID-W~\cite{droidw} and joint camera/hand refinement \\
\makecell[l]{EgoVerse~\cite{egoverse}\\(paper aggregate)} & Daily/work activities & Aria: MPS; partner vision-based estimators are not fully specified & Aria: MPS; partner SLAM systems are not fully specified \\
EgoVerse-A~\cite{egoverse} & Six tabletop tasks & Aria MPS hand tracking & Aria MPS visual--inertial SLAM \\
\makecell[l]{EgoVerse~\cite{egoverse}\\(RGB stereo)} & Daily/work activities & Specific generator not disclosed & Specific generator not disclosed \\
Xperience-10M~\cite{xperience10m} & Daily/work activities & Not disclosed in the card or linked toolkit & SLAM trajectories are listed; the generation method is not disclosed \\
EgoViz-120~\cite{egoviz120} & Cleaning, food preparation, laundry, etc. & Not disclosed & Not disclosed \\
EgoLive~\cite{egolive} & Service work & HaMeR initialization and stereo MANO optimization & Stereo--inertial ORB-SLAM3 \\
EgoX-Data-6M~\cite{egoxperience} & Scripted manipulation/locomotion & Stereo keypoint triangulation; MANO fitting with shared shape and temporal terms & SLAM on the headset's four cameras; the specific SLAM implementation is not named \\
\midrule
\textbf{EgoREACH} (ours) & Manufacturing, craft, repair, etc. & StereoREACH: wearer association, stereo shape calibration and temporal fitting & Stereo-depth-constrained DROID-W; IMU gravity alignment and trajectory screening \\
\midrule
MEgoVista~\cite{megovista} & Workplace examples & Ownership-aware detector; three-view depth fusion and sequence optimization & Rig-constrained reconstruction, calibrated-baseline initialization and IMU gravity alignment \\
\bottomrule
\end{tabular}
\par\smallskip
\begin{minipage}{\textwidth}
\footnotesize
Not disclosed means that labels are supplied but their generation method is unspecified; Not provided means that the compared release lacks those labels.
\end{minipage}
\end{table*}

\Cref{tab:supp_dataset_access,tab:supp_dataset_methods} expand \cref{tab:datasets} with dataset access, IMU availability and annotation methods, including datasets omitted from the main comparison and the MEgoVista method.
We checked official papers, dataset cards, linked repositories and visible release file lists as of November 12, 2026.
The main table selects datasets that provide 3D hand and camera annotations and can be obtained for research, directly or after sign-up or agreement.

\paragraph{Comparison conventions.}
Hours count one egocentric timeline per wearer, excluding exocentric footage and robot demonstrations.
Video type describes the egocentric appearance views, excluding auxiliary SLAM cameras.
HOT3D's Aria and Quest~3 hours follow from its reported recording minutes (Appendix~A.3).
Except for the EgoVerse RGB-stereo release below, durations are those reported by the sources.
Camera pose denotes the 6-DoF motion of the headset camera or device, and IMU denotes documented IMU measurements.

\paragraph{EgoVerse components and stereo durations.}
EgoVerse-A is the 75-hour academic Aria component; the 1,362-hour paper aggregate and the later RGB-stereo release have different scopes.
The RGB-stereo row counts its 33,028 bimanual episodes with two RGB views and non-empty language annotations.
Summing the valid frames of these episodes gives 933.5 hours.
EgoViz-120's 120.4 hours are its reported clip duration.

\renewcommand{\dblfloatpagefraction}{0.7}
\clearpage

\end{document}